\PassOptionsToPackage{table}{xcolor}
\documentclass{article}

\usepackage{iclr2027_conference,times}

\usepackage{booktabs}
\usepackage{multirow}
\usepackage[table]{xcolor}
\definecolor{myorange}{HTML}{FDF6EC}
\definecolor{myblue}{HTML}{EEF4FB}
\definecolor{mycyan}{HTML}{ECF3FA}
\definecolor{mygreen}{HTML}{1B4F8C}
\definecolor{secclosed}{HTML}{F1F5F9}
\definecolor{secbase}{HTML}{FDF6EC}
\definecolor{sectool}{HTML}{EEF4FB}
\definecolor{seclatent}{HTML}{F1F5FA}
\definecolor{secmatch}{HTML}{ECF3FA}
\definecolor{rowours}{HTML}{DCEAF7}
\definecolor{rowdelta}{HTML}{EFF6FF}
\definecolor{colmacro}{HTML}{F3F7FC}
\definecolor{gainpos}{HTML}{1B4F8C}
\definecolor{lossneg}{HTML}{9A4A1E}
\definecolor{accentgreen}{HTML}{1B4F8C}
\definecolor{accentblue}{HTML}{1B4F8C}
\newcommand{\gain}[1]{\textcolor{gainpos}{\textbf{#1}}}
\newcommand{\drop}[1]{\textcolor{lossneg}{\textbf{#1}}}
\newcommand{\secbest}[1]{\underline{#1}}

\usepackage[utf8]{inputenc}
\usepackage[T1]{fontenc}
\usepackage{hyperref}
\usepackage{url}
\usepackage{booktabs}
\usepackage{amsfonts}
\usepackage{microtype}
\usepackage{xcolor}
\usepackage{graphicx}
\usepackage{amsmath}
\usepackage{colortbl}
\usepackage{multirow}
\usepackage{graphicx}
\usepackage{subcaption}
\usepackage[table]{xcolor}
\usepackage{tabularx}
\usepackage{amsthm}
\usepackage{enumitem}
\usepackage{wrapfig}
\usepackage{float}
\usepackage{adjustbox}
\usepackage{array}
\usepackage{amssymb}
\usepackage{tcolorbox}
\tcbuselibrary{breakable}

\title{Fused Multi-Latent Reasoning: Unified Multimodal Reasoning in Latent Space}

\iclrfinalcopy
\author{%
\normalfont
Tianrun Xu$^{1,2,3}$,
Qixun Wang$^{4}$,
Yue Sun$^{5}$,
Yuan Wang$^{6}$,
Fengyun Rao$^{3}$,
Jing LYU$^{3}$, \\
Yifan Sun$^{3}$,
Jing Liu$^{7,*}$,
Feng Chen$^{1,*}$ \\[4pt]
$^{1}$Department of Automation, Tsinghua University \quad
$^{2}$Beijing Zhongguancun Academy \\
$^{3}$WeChat Vision, Tencent Inc. \quad
$^{4}$Peking University \\
$^{5}$China Agricultural University \quad
$^{6}$Department of Electronic Engineering, Tsinghua University \\
$^{7}$Institute of Automation, Chinese Academy of Sciences \\[4pt]
{\footnotesize\texttt{xtr24@mails.tsinghua.edu.cn, jliu@nlpr.ia.ac.cn, chenfeng@mail.tsinghua.edu.cn}}
}

\hypersetup{hidelinks}

\begin{document}

\maketitle
\lhead{Published as a conference paper at ICLR 2027}
\begingroup\renewcommand\thefootnote{*}\footnotetext{Corresponding authors.}\endgroup
\suppressfloats[t]

\begin{abstract}
    Vision-language reasoning often unfolds through intermediate steps that mix textual reasoning, visual evidence, and cross-modal grounding. Existing latent reasoning methods attempt to move such processes into latent space, but they typically rely on unimodal or weakly coupled supervision, leaving latent units poorly aligned with the multimodal reasoning steps they replace and prone to losing task-relevant visual evidence or semantic intent during compression. Our key insight is that high-dimensional vision-language embeddings can compress interleaved textual-visual reasoning sequences into dense representations that, after adaptation, serve as informative latent units for multimodal reasoning. In this work, we propose \textbf{Fused Multi-Latent Reasoning (FMLR)}, a latent-space reasoning framework that learns latent units supervised by fused textual-visual step representations. By distilling step-level multimodal embeddings into latent units, FMLR enables the model to reason over implicit multimodal states. To further improve latent reasoning and control its length, we introduce \textbf{Minimum-Sufficient Latent GRPO (MSL-GRPO)}, which combines answer correctness, threshold-based early sufficiency, and a per-unit latent cost to learn concise reasoning and explicit stopping decisions. Experiments on challenging vision-language reasoning benchmarks show that FMLR improves accuracy while producing substantially fewer output tokens than explicit-reasoning baselines. Code and datasets will be released upon acceptance.
\end{abstract}

\section{Introduction}
Multimodal large language models (MLLMs)~\citep{alayrac2022flamingo,li2023blip,zhu2023minigpt,liu2023visual,liu2024improved,peng2023kosmos,bai2023qwen,team2023gemini,chen2024internvl,chen2024far,xu2025ouro,5team2025glm45agenticreasoningcoding,yan2026act,zheng2026interactivevisualgymevaluating,li2026correcting,ren2026timelineaugmentinglongvideomemory} have recently advanced rapidly, significantly improving the integration of visual perception and language understanding. These models have demonstrated strong performance on a wide range of tasks, including visual question answering, image captioning, and multimodal reasoning. However, as tasks become more complex, requiring fine-grained perception and multi-step reasoning, existing MLLMs still struggle to reliably ground intermediate reasoning in visual evidence, leading to unfaithful or inconsistent predictions.
\begin{figure*}[t]
    \centering
    \includegraphics[width=\textwidth]{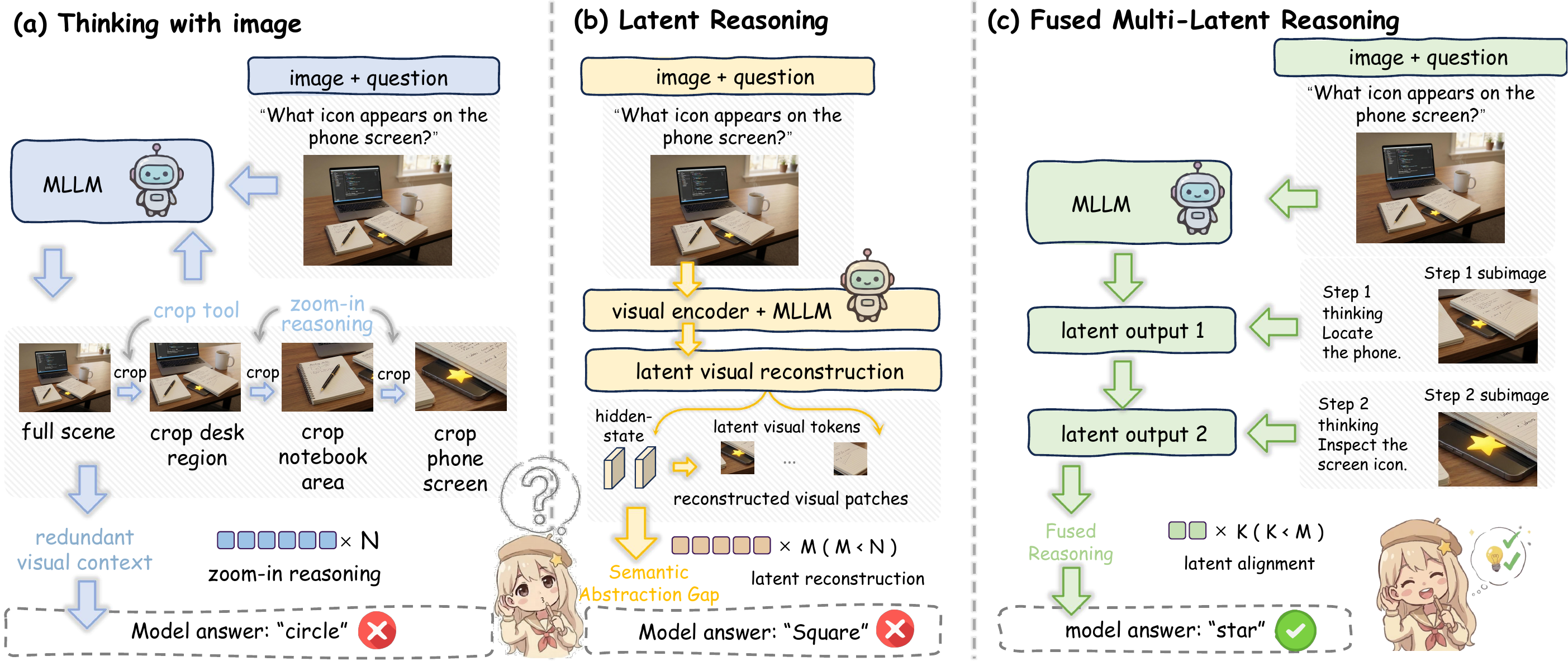}
    \caption{
Comparison of visual reasoning paradigms. (a) “Thinking with images” on repeated visual-text interactions over cropped regions. (b) Latent Reasoning reconstructs multi-token visual or textual features. (c) Fused Multi-Latent Reasoning fuses multimodal reasoning into compact latent embeddings and aligns them with model hidden states for unified reasoning.
}
    \label{fig:main}
\end{figure*} 

Recent ``thinking with images''~\citep{zheng2025deepeyes, fan2025grit,xu2025defacto,pixelreasoner,su2025thinking} approaches enable MLLMs to perform multi-step reasoning by explicitly interleaving textual thoughts with visual grounding operations. As illustrated in Fig.~\ref{fig:main}(a), this paradigm provides interpretable reasoning traces, but it also introduces long textual chains, repeated cross-modal interactions, and substantial inference overhead. Latent reasoning methods~\citep{li2025latent,wang2025monet,xu2026semanticenrichedlatentvisualreasoning,li2026imaginationhelpsvisualreasoning,zhang2026crystalspontaneousemergencevisual} reduce this cost by moving intermediate reasoning into hidden space, allowing models to reason with latent states instead of fully verbalized token sequences, as shown in Fig.~\ref{fig:main}(b). Despite this progress, existing latent reasoning methods still leave open how each latent unit should be formed. Most approaches obtain latent states through visual alignment, intermediate distillation, or sequential latent generation, which improves efficiency but does not directly define what reasoning content a latent unit should preserve. In multimodal reasoning, each intermediate step usually contains semantic intent, relevant visual evidence, and their cross-modal relation. A high-dimensional vision-language embedding provides a natural carrier for these components, since it can condense an interleaved textual-visual sequence into a single dense representation. Recent studies suggest that latent states can carry more reasoning information than explicit token-level traces~\citep{tan2026thinksilentlythinkfast}, further supporting the use of such information-rich representations as reasoning units. This motivates a fused latent reasoning paradigm, where condensed step-level vision-language embeddings are adapted into latent units for subsequent multimodal reasoning.

Building on this motivation, we propose \textbf{Fused Multi-Latent Reasoning (FMLR)}, which uses fused vision-language representations to supervise latent reasoning slots (Fig.~\ref{fig:main}(c)). Stage~1 aligns hidden states with targets derived from paired reasoning text and visual evidence. Stage~2, \textbf{Minimum-Sufficient Latent GRPO (MSL-GRPO)}, optimizes a stochastic policy over full latent vectors, stop/continue decisions, and answer tokens. Its reward combines answer correctness, early attainment of a sufficiency threshold, and a cost for each generated latent action. This formulation encourages confident intermediate states and concise trajectories while explicitly optimizing stopping decisions.

Our contributions are summarized as follows:
\begin{itemize}
    \item We propose \textbf{Fused Multi-Latent Reasoning (FMLR)}, a latent-space reasoning framework that converts fused vision-language step representations into latent reasoning units carrying semantic intent, visual evidence, and cross-modal grounding.

    \item We introduce \textbf{Minimum-Sufficient Latent GRPO (MSL-GRPO)} to jointly optimize answer correctness, early sufficiency, and latent reasoning length.

    \item We construct two datasets, \textbf{FMLR-400K-SFT} for multimodal reasoning traces and \textbf{FMLR-510K-EMB} for fused embedding adaptation, supporting the learning of vision-language latent reasoning units.

\end{itemize}

\section{Related Work}

\paragraph{Thinking with Images.} A major line of multimodal reasoning makes visual evidence an explicit part of the reasoning process by introducing intermediate images, visual operations, or image-text interleaving during inference. COGCOM~\citep{qi2025cogcomvisuallanguagemodel} and V*~\citep{wu2024v} treat reasoning as a sequence of grounded visual actions, such as cropping, searching, OCR, or region-level inspection, so that the model can progressively acquire missing evidence instead of relying on a single static view. GRIT~\citep{fan2025grit}, DeepEyes~\citep{zheng2025deepeyes}, MLLMs Know Where to Look~\citep{zhang2025mllms}, PixelReasoner~\citep{pixelreasoner} and Chain-of-Focus~\citep{zhang2025chain} further improve this paradigm with adaptive region selection or zoom-in policies, enabling the model to refine attention over small or ambiguous visual details. Visual-RFT~\citep{Liu_2025_ICCV} and related reinforcement-based approaches improve the faithfulness of these explicit reasoning traces by encouraging closer alignment between intermediate reasoning steps and visual evidence. Beyond direct image manipulation, StruVis~\citep{lyu2026struvisenhancingreasoningbasedtexttoimage} uses structured visual states as lightweight intermediate representations, while ThinkMorph~\citep{gu2026thinkmorphemergentpropertiesmultimodal} studies interleaved image-text reasoning and shows that explicitly alternating modalities can provide complementary reasoning steps. Although these methods offer strong grounding and interpretability, they usually depend on repeated visual operations or explicit multimodal traces at test time, which increases inference cost and makes reasoning tightly coupled to the design of external or visible intermediate states.

\paragraph{Implicit Latent-Space Reasoning.} Recent work suggests that reasoning is more fundamentally driven by latent-state trajectories than by surface chain-of-thought alone~\citep{wang2026llmreasoninglatentchain}. In contrast to explicit visual reasoning, latent reasoning methods shift part of the reasoning process into hidden representations, aiming to improve efficiency while avoiding repeated explicit visual interaction. In LLMs~\citep{chenreconciling,chen2025exploring,zhang2025neural}, COCONUT~\citep{hao2025traininglargelanguagemodels}, SIM-CoT~\citep{wei2025sim}, and related latent CoT methods~\citep{deng2026llmlatentreasoningchain,tan2026thinksilentlythinkfast} show that intermediate reasoning can be compressed into continuous hidden states, while adaptive variants such as System-1.5 Reasoning~\citep{wang2025system15reasoningtraversallanguage}, Hybrid Latent Reasoning~\citep{yue2025hybridlatentreasoningreinforcement}, and Inner Thinking Transformer~\citep{chen-etal-2025-inner} explore when and how latent computation should be combined with token-space reasoning. Extending this idea to multimodal settings, LVR~\citep{li2025latent} introduces latent visual reasoning by reconstructing task-relevant visual semantics from hidden states and integrating them into autoregressive inference. Follow-up work enriches this latent interface from different angles~\citep{xu2026semanticenrichedlatentvisualreasoning}: Monet~\citep{wang2025monet} uses staged supervision and latent-level reinforcement learning, Machine Mental Imagery~\citep{yang2025machinementalimageryempower} encourages internal visual imagination, Latent Sketchpad~\citep{zhang2025latentsketchpadsketchingvisual} provides a sketch-like latent workspace, and Reasoning Within the Mind~\citep{liu2026reasoningminddynamicmultimodal} studies dynamic multimodal interleaving inside latent space. Mull-Tokens~\citep{ray2025mulltokensmodalityagnosticlatentthinking} proposes modality-agnostic latent thinking tokens, while CoVT~\citep{qin2025chainofvisualthoughtteachingvlmsthink} preserves dense perceptual cues such as depth, edges, and segmentation in continuous visual thought tokens. RoT~\citep{wang2026renderofthoughtrenderingtextualchainofthought} and OneLatent~\citep{lv2026onelatentsingletokencompressionvisual} show that latent reasoning can also be supervised or compressed through more structured bottlenecks. At the same time, CapImagine~\citep{li2026imaginationhelpsvisualreasoning} questions whether current latent visual tokens are always causally effective, suggesting that the key challenge is not only to hide reasoning in latent space, but to make latent representations semantically informative, stable, and reusable across different reasoning queries.

\section{Method}
\subsection{Overview}

\begin{figure*}[t]
    \centering
    \includegraphics[width=\textwidth]{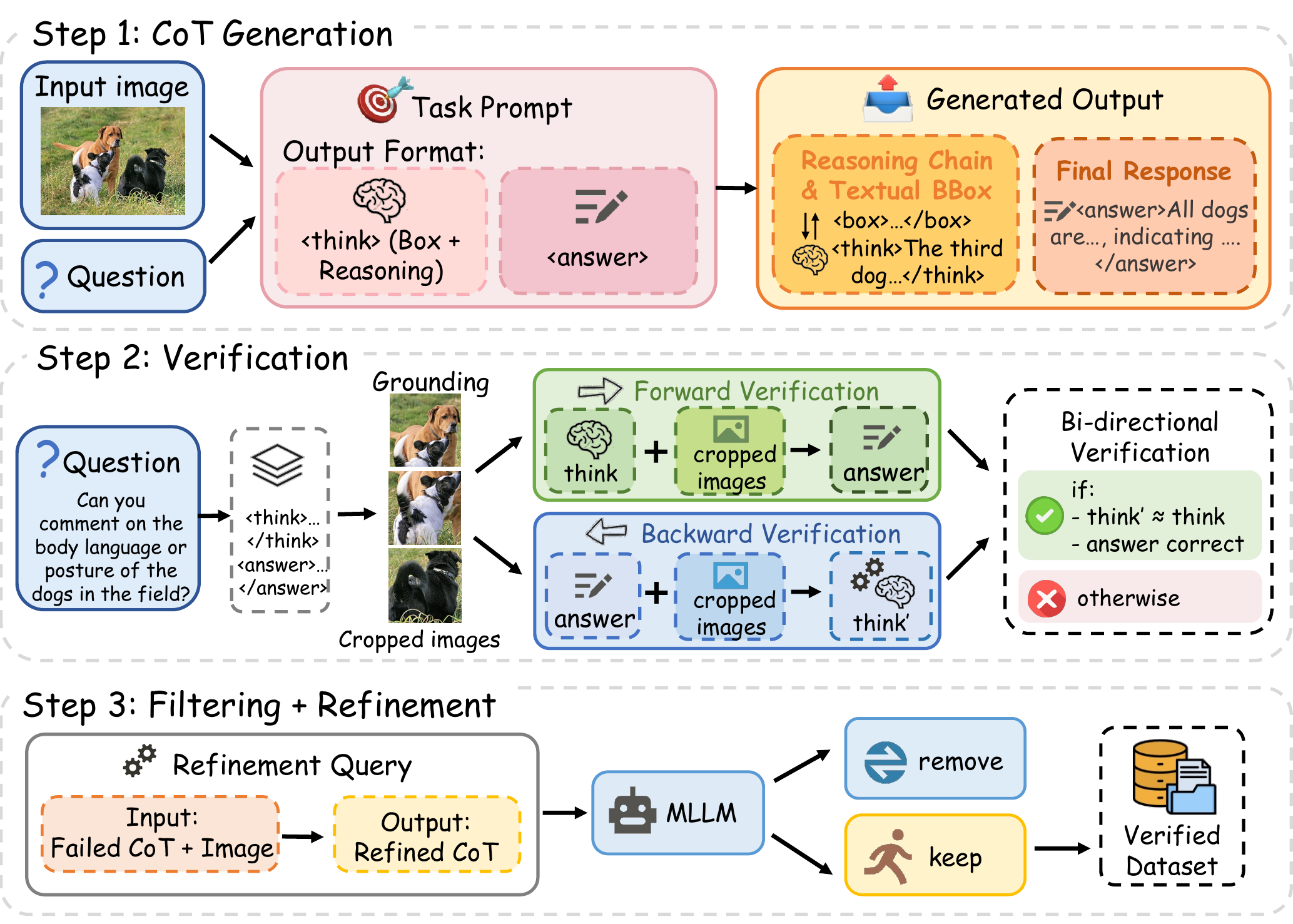}
    \caption{Overview of the data construction pipeline, which consists of three steps: multimodal CoT generation, verification, and sample filtering with reasoning refinement.}
    \label{fig:data_construction}
\end{figure*}

\begin{figure*}[t]
    \centering
    \includegraphics[width=\textwidth]{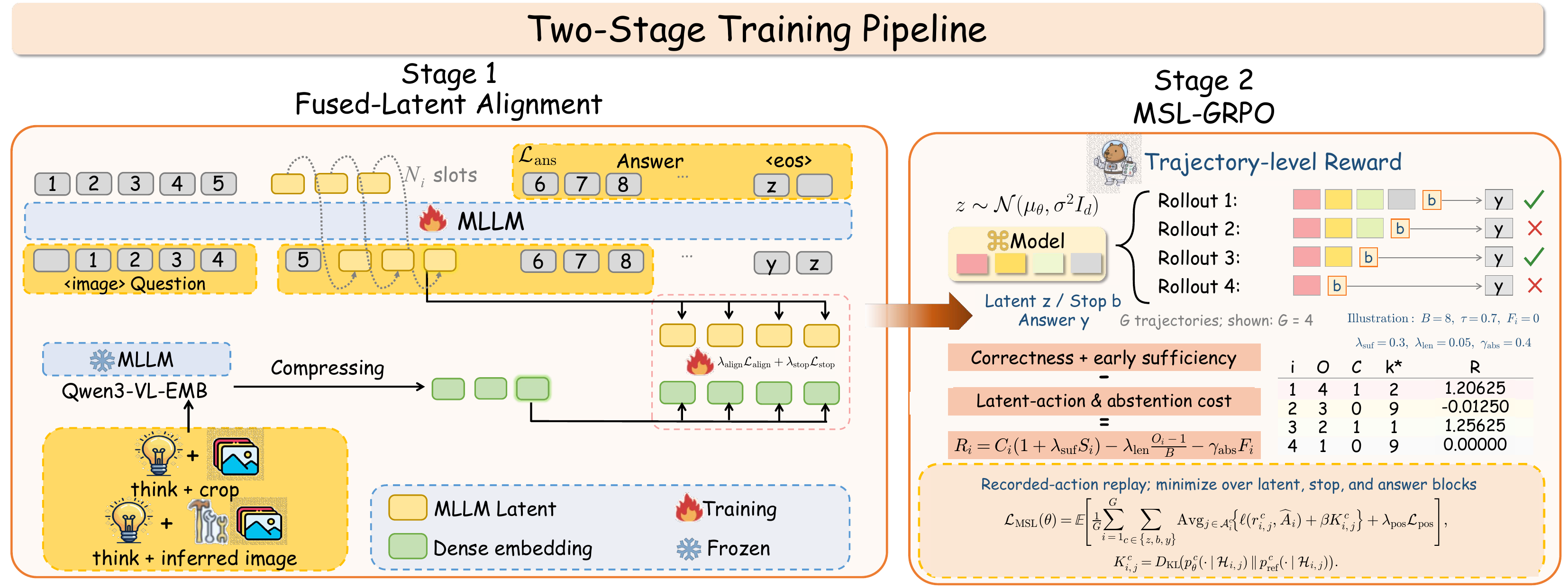}
    \caption{Overview of the Fused Multi-Latent Reasoning training pipeline.}
    \label{fig:framework}
\end{figure*}

Figure~\ref{fig:data_construction} shows the construction of the multimodal supervision: interleaved traces are generated, checked, and refined. Stage~1 aligns latent hidden states with fused targets derived from this supervision. Stage~2 initializes from the Stage-1 model and optimizes latent actions and stopping with MSL-GRPO on multi-step reasoning prompts, using answer correctness, threshold-based early sufficiency, and actual latent count. Figure~\ref{fig:framework} summarizes the training procedure.

\subsection{Data Construction}
\label{subsec:data_construction}

The data construction pipeline constructs a reasoning-trace resource and a fused-embedding resource to support Stage-1 alignment and Stage-2 policy optimization. For SFT we start from Visual CoT~\citep{shao2024visual}, where each raw sample is $x=(I,q,a)$ with image $I$, question $q$, and answer $a$. As shown in Fig.~\ref{fig:data_construction}, the SFT-stage construction has three steps: CoT generation, verification, and filtering with refinement.

\paragraph{Step 1: CoT Generation.}
Given $(I_i,q_i)$, we prompt an MLLM to generate a multimodal reasoning chain $T_i=\{s_{i,1},\dots,s_{i,M_i}\}$, where each reference step $s_{i,j}$ pairs a bounding box with a reasoning statement. Here $M_i$ counts reference reasoning steps, not generated latent actions. The output is a reasoning trace and a final answer.

\paragraph{Step 2: Verification.}
The generated CoT may contain noisy box references, weak steps, or answer--reasoning mismatches, so we run a bidirectional verification. We first crop every box from the image, which gives step-wise grounded visual evidence. \textit{Forward verification} asks the MLLM to predict the answer from the question, the reasoning chain, and the crops, testing whether they support the answer. \textit{Backward verification} asks it to reconstruct the chain from the question, the answer, and the crops, testing whether the trace is recoverable. We keep a sample only if an LLM judge finds both the forward answer correct and the reconstructed trace consistent with the original. All verification uses Qwen3-VL-235B~\citep{bai2025qwen3vltechnicalreport}; prompts are in Appendix~\ref{app:verification_prompts}.

\paragraph{Step 3: Filtering and Refinement.}
Failed samples are refined rather than discarded: we regenerate their boxes and reasoning steps with the same MLLM and re-verify. We refine about 71{,}635 problematic samples this way, yielding the verified SFT dataset \textbf{FMLR-400K-SFT}, which keeps for each sample the image, question, answer, reasoning chain, and its crops. Examples are in Appendix~\ref{app:dataset_vis}.

\paragraph{Embedding Dataset Construction.}
For the fused embedding dataset we use verified Visual CoT traces plus 117{,}450 ZebraCoT~\citep{li2025zebracotdatasetinterleavedvision} samples (after removing 2D-only data). Each reference step's text and paired visual evidence are jointly encoded by Qwen3-VL-Embedding-8B~\citep{li2026qwen3vlembeddingqwen3vlrerankerunifiedframework}, yielding step representations $\{e^{\mathrm{step}}_{i,j}\}_{j=1}^{M_i}$. Each example supplies an ordered list of latent targets $E_i=\{e_{i,n}\}_{n=1}^{N_i}$ and matching placeholder positions. $N_i$ counts supervised latent slots, while $M_i$ counts reference steps. The resulting \textbf{FMLR-510K-EMB} provides fused targets for Stage-1 alignment.

\subsection{Stage 1: Fused-Latent Alignment}
\label{subsec:stage1_alignment}

Stage~1 trains Qwen3-VL-8B via on-policy autoregressive latent unrolling ($N_i\le 6$) on fused supervision from \mbox{FMLR-510K-EMB}. For example $i$, let $N_i$ count its latent targets, $h_{i,n}$ be the emitted hidden state at step $n$ (fed recurrently with stop-gradient slot rollouts into slot $n$ to match test-time rollout), and $e_{i,n}$ be the paired fused target ($d=4096$). Training combines answer cross-entropy, dual MSE--cosine alignment, and binary stop calibration:
\begin{equation}
\label{eq:stage1_alignment}
\begin{aligned}
\mathcal{L}_{\mathrm{align},i}
&=\frac{1}{N_i}\sum_{n=1}^{N_i}\!\left(\frac{\|h_{i,n}-e_{i,n}\|_2^2}{d}+\lambda_{\mathrm{cos}}\bigl(1-\cos(h_{i,n},e_{i,n})\bigr)\right),\\
\mathcal{L}_{\mathrm{stage1}}
&=\mathcal{L}_{\mathrm{ans}}+\lambda_{\mathrm{align}}\,\mathbb{E}_i\!\left[\mathcal{L}_{\mathrm{align},i}\right]+\lambda_{\mathrm{stop}}\,\mathbb{E}_i\!\left[\mathcal{L}_{\mathrm{stop},i}\right].
\end{aligned}
\end{equation}
In Eq.~\eqref{eq:stage1_alignment}, $\lambda_{\mathrm{cos}}=0.25$, $\lambda_{\mathrm{align}}=0.15$, and $\lambda_{\mathrm{stop}}=0.15$; $\mathcal{L}_{\mathrm{stop},i}$ supervises binary continuation ($n<N_i$) versus termination ($n=N_i$) over $[\texttt{<latent>},\texttt{</latent\_end>}]$, while $\mathcal{L}_{\mathrm{ans}}$ supervises only final answer tokens.

The alignment, stop-calibration, and answer objectives serve complementary purposes. The fused target supplies a step-level multimodal signal combining each reasoning statement with its referenced visual crop, stop supervision prevents single-step boundary collapse, and answer supervision links latent states to the final task, providing a calibrated base for Stage~2.

\subsection{Stage 2: Minimum-Sufficient Latent GRPO}
\label{subsec:stage2_mslgrpo}

MSL-GRPO starts from the frozen Stage-1 weights and trains rank-$64$ LoRA adapters ($\alpha=128$) across language-backbone and vision--language merger projections on non-flat multi-step reasoning prompts drawn from \mbox{FMLR-510K-EMB}. Given an image-question pair $x$, the old policy samples $G$ trajectories, each containing full latent actions $z_i^{(1:O_i)}$, non-forced binary stopping decisions $b_i$, and answer tokens $y_i^{(1:T_i^{y})}$, rewarding answer correctness and early sufficiency at threshold $\tau$ while penalizing redundant latent steps and spurious abstentions.

\paragraph{Continuous actions with a common support.}
Let $\mathcal{H}_{i,k}$ contain the input and all previously recorded actions, and let $\mu_\theta(\mathcal{H}_{i,k})\in\mathbb{R}^{d}$ be the last language-model hidden state before latent action $k$. We use Gaussian exploration scale $\sigma=0.35$ (warm-started from $0.45$; Appendix~\ref{app:implementation}) and sample a full-dimensional action:
\begin{equation}
\label{eq:latent_density}
\begin{aligned}
z_i^{(k)}&=\mu_\theta(\mathcal{H}_{i,k})+\sigma\varepsilon_{i,k},
\qquad \varepsilon_{i,k}\sim\mathcal{N}(0,I_d),\\
\log p_\theta^z(z\mid\mathcal{H})
&=-\frac{\|z-\mu_\theta(\mathcal{H})\|_2^2}{2\sigma^2}
-\frac{d}{2}\log(2\pi\sigma^2).
\end{aligned}
\end{equation}
Eq.~\eqref{eq:latent_density} gives every policy the common support $\mathbb{R}^{d}$ at a fixed history. The sampled latent vectors are retained for likelihood evaluation and replay.

\paragraph{Stopping and answer policies.}
After the minimum of one latent action ($k\ge 1$), let $\mathcal{H}_{i,k}^{+}$ denote the history after appending the just-emitted $z_i^{(k)}$; the LM-head logits for the latent and latent-end tokens define
\begin{equation}
\label{eq:stop_policy}
q_\theta(\mathcal{H}_{i,k}^{+})
=\operatorname{softmax}
\left([u_\theta^{\mathrm{latent}}(\mathcal{H}_{i,k}^{+})+b_{\mathrm{cont}}\mathbb{I}[k<3],\;
       u_\theta^{\mathrm{end}}(\mathcal{H}_{i,k}^{+})]\right),
\qquad b\sim\operatorname{Categorical}(q_\theta),
\end{equation}
where $b=0$ continues, $b=1$ stops, and $b_{\mathrm{cont}}=3.82$ calibrates early multi-step continuation identically across rollout, replay, and adaptive inference within budget $B=8$ (giving executed latent depth $K=O_i\in[1,B]$). After exit, a shared latent-end boundary and answer prefix condition answer generation, sampled from the full vocabulary at temperature $1.0$--$1.05$ until EOS or 48 tokens (64 at inference). Policy probabilities and KL terms cover only sampled actions, excluding forced boundaries and the fixed answer prefix.

\paragraph{Correctness, sufficiency, and latent cost.}
A deterministic scorer returns $C_i\in\{0,1\}$ by comparing the parsed final answer with the reference choice. An unambiguous correct label or uniquely matching option text receives one; malformed or conflicting answers receive zero. For each latent prefix, an independent answer branch of the old policy scores the canonical choice labels after the shared latent-end boundary and answer prefix. Let $p_i^{(k)}$ be the correct label's probability normalized over these choices. With budget $B=8$,
\begin{equation}
\label{eq:sufficiency}
k_i^*=\min\!\left(\{1\le k\le O_i:p_i^{(k)}\ge\tau\}\cup\{B+1\}\right),
\qquad S_i=\mathbb{I}[k_i^*\le B]\!\left(1-\frac{|O_i-k_i^*|}{B}\right).
\end{equation}
Here $k_i^*$ is the first threshold crossing ($B+1$ denotes no crossing and $S_i=0$), so $S_i$ peaks at $1$ when the trajectory stops right at $O_i=k_i^*$. The probe scores in Eq.~\eqref{eq:sufficiency} and resulting rewards are fixed during each update. Combining sufficiency, correctness, latent step cost, and a false-abstention penalty $\gamma_{\mathrm{abs}}$ on five-choice items where a non-abstention item predicts abstention option \texttt{E} ($F_i=1$, else $0$), we define for $1\le O_i\le B$:
\begin{equation}
\label{eq:reward}
R_i=C_i\bigl(1+\lambda_{\mathrm{suf}}S_i\bigr)-\lambda_{\mathrm{len}}\frac{O_i-1}{B}-\gamma_{\mathrm{abs}}F_i,
\end{equation}
with the length term clamped to $\max(0,O_i-1)/B$ in the $\min K=0$ ablation so zero-step rollouts never receive a positive length bonus. We use $B=8$, $\tau=0.7$ ($0.72$ in high-resolution stages), $\lambda_{\mathrm{suf}}=0.3$ ($0.25$ at high resolution), $\lambda_{\mathrm{len}}=0.05$, and $\gamma_{\mathrm{abs}}=0.4$. Once $k_i^*$ is reached, appending $m$ extra latent steps on a correct trajectory ($C_i=1$) at unchanged abstention status reduces reward by $(\lambda_{\mathrm{suf}}+\lambda_{\mathrm{len}})m/B$; correct trajectories score at least $0.956$, strictly above any incorrect rollout ($\le 0$).

For example, a correct trajectory with $k_i^*=2$ receives reward $1.294$ when stopping after two latent actions versus $1.206$ at four, directly rewarding minimal sufficient prefixes over redundant transitions.

\paragraph{Replay and clipped optimization.}
We record the sampled actions, old log-probabilities, and rewards. During optimization, the current and reference policies evaluate the same recorded actions and histories. Let $\mathcal{A}_i^z$, $\mathcal{A}_i^b$, and $\mathcal{A}_i^y$ index the latent, sampled stopping, and answer actions. For action $j$ in block $c\in\{z,b,y\}$,
\begin{equation}
\label{eq:action_ratio}
r_{i,j}^{c}
=\frac{p_\theta^{c}(a_{i,j}^{c}\mid\mathcal{H}_{i,j})}
       {p_{\theta_{\mathrm{old}}}^{c}(a_{i,j}^{c}\mid\mathcal{H}_{i,j})},
\qquad
\widehat A_i=\frac{R_i-\overline R}
{\operatorname{std}(R_1,\ldots,R_G)+10^{-5}}.
\end{equation}
The group advantage $\widehat A_i$ of Eq.~\eqref{eq:action_ratio} is shared across all three action blocks; groups with zero correct rollouts or near-zero dispersion ($\operatorname{std}\le 10^{-4}$) receive $\widehat A_i=0$. We sample $G=8$ trajectories per prompt ($G=6$ at high resolution $\ge 3.8$MP) and include a lightweight Best-of-$G$ positive-trajectory anchor ($\lambda_{\mathrm{pos}}=0.12$) on the highest-reward correct rollout $i^*=\arg\max_{i:C_i=1}R_i$, defined as $\mathcal{L}_{\mathrm{pos}}=-\frac{1}{G}\bigl(\operatorname{Avg}_{j\in\mathcal{A}_{i^*}^y}\log p_\theta^y(a_{i^*,j}^y\mid\mathcal{H}_{i^*,j})+0.25\operatorname{Avg}_{j\in\mathcal{A}_{i^*}^b}\log p_\theta^b(a_{i^*,j}^b\mid\mathcal{H}_{i^*,j})\bigr)$ (and $0$ if no rollout is correct). Define $\operatorname{Avg}_{j\in\mathcal A}$ as the arithmetic mean for a nonempty block and zero for an empty block. The joint trajectory density factorizes over the recorded free actions as
\begin{equation}
\label{eq:trajectory_density}
p_\theta(\mathcal T_i\mid x)
=\prod_{c\in\{z,b,y\}}\prod_{j\in\mathcal A_i^c}
p_\theta^c(a_{i,j}^c\mid\mathcal H_{i,j}).
\end{equation}
Deterministic boundaries and the fixed answer prefix enter only as conditioning context. Clipping each action ratio gives:
\begin{equation}
\label{eq:clipped_loss}
\ell(r,A)=-\min\{rA,\operatorname{clip}(r,1-\epsilon,1+\epsilon)A\}.
\end{equation}
Let $K_{i,j}^{c}=D_{\mathrm{KL}}(p_\theta^c(\cdot\mid\mathcal H_{i,j})\Vert p_{\mathrm{ref}}^c(\cdot\mid\mathcal H_{i,j}))$ be the conditional KL for a recorded history. With $\epsilon=0.2$ and $\beta=0.04$ ($0.035$--$0.06$ across stages; Appendix~\ref{app:implementation}), the minimized loss combines Eq.~\eqref{eq:clipped_loss}, these conditional KL regularizers, and the Best-of-$G$ positive anchor:
\begin{equation}
\label{eq:msl_loss}
\mathcal L_{\mathrm{MSL}}
=\mathbb E\left[
\frac{1}{G}\sum_{i=1}^{G}\sum_{c\in\{z,b,y\}}
\operatorname{Avg}_{j\in\mathcal A_i^c}
\left\{\ell(r_{i,j}^c,\widehat A_i)+\beta K_{i,j}^{c}\right\}
+\lambda_{\mathrm{pos}}\mathcal L_{\mathrm{pos}}
\right].
\end{equation}
The reference is the same frozen base model with LoRA adapters disabled. The latent KL is exactly
\begin{equation}
\label{eq:latent_kl}
D_{\mathrm{KL}}\!\left(p_\theta^z\Vert p_{\mathrm{ref}}^z\right)
=\frac{\|\mu_\theta-\mu_{\mathrm{ref}}\|_2^2}{2\sigma^2}.
\end{equation}
We pair Eq.~\eqref{eq:latent_kl} with exact categorical KL for stopping and answer actions on the same recorded history, regularizing all three blocks toward the frozen reference.

At inference, latent actions equal their means, stopping selects the larger logit in Eq.~\eqref{eq:stop_policy} within $[1,B]$, and answer decoding is greedy (up to 64 tokens; Appendix~\ref{app:implementation}).

\section{Experiments}
\subsection{Experiment Setup}
\paragraph{Training Setup.}
Our primary experiments build on Qwen3-VL-8B~\citep{bai2025qwen3vltechnicalreport}. While we construct the full \mbox{FMLR-400K-SFT} and \mbox{FMLR-510K-EMB} corpora as general-purpose resources, for computational efficiency we train our models on a curated, difficulty-balanced subset: \textbf{70{,}365} samples ($\approx\mathbf{13.5\%}$ of \mbox{FMLR-510K-EMB}) for Stage-1 fused-latent alignment, followed by \textbf{20{,}588} non-flat multi-step reasoning prompts ($\approx\mathbf{17.5\%}$ of the 117K reasoning pool, or $\approx\mathbf{4.0\%}$ of \mbox{FMLR-510K-EMB}) for Stage-2 MSL-GRPO (Appendix~\ref{app:implementation}). Notably, training on under $14\%$ of our full corpus already achieves strong performance across all benchmarks.

\paragraph{Benchmarks.}
We evaluate across 8 vision-centric benchmarks totaling 13{,}266 questions: V$^*$~\citep{wu2024v} ($N=191$), HRBench-4K/8K~\citep{hrbench} ($N=800$ each), MME-RealWorld-Lite~\citep{zhang2025mmerealworldmultimodalllmchallenge} ($N=1{,}919$), MMVP~\citep{tong2024eyeswideshutexploring} ($N=300$), AI2D~\citep{kembhavi2016diagram} ($N=3{,}088$), TextVQA~\citep{singh2019towards} ($N=5{,}000$), and VisualPuzzles~\citep{song2025visualpuzzlesdecouplingmultimodalreasoning} ($N=1{,}168$). Following standard protocol, TextVQA uses official fractional-credit VQA scoring ($\min(\text{count}/3,1)$ over 10 annotations), while the other seven use binary accuracy. Macro averages (Macro8/Macro4, table-level Mean $K$ and Tok) average equally across benchmarks before display rounding, whereas latency and step histograms pool across all queries.

\paragraph{Baselines.}
We compare FMLR against four categories of multimodal models: (1) closed-source frontier models, including GPT-4o~\citep{gpt4o_20240806}, Gemini-2.0-Flash and Gemini-2.5-Pro (Thinking)~\citep{comanici2025gemini}, GPT-5 variants~\citep{singh2025openai}, and Claude 3.5 Sonnet~\citep{anthropic2024claude35sonnet}; (2) open-source base VLMs, Qwen3-VL-8B (Thinking) and Qwen3-VL-8B (Instruct)~\citep{bai2025qwen3vltechnicalreport}, evaluated under the same protocol; (3) explicit visual tool-use models, including PixelReasoner~\citep{pixelreasoner}, DeepEyes~\citep{zheng2025deepeyes}, and DeepEyesV2~\citep{hong2025deepeyesv2}; and (4) latent reasoning baselines, including LVR-7B~\citep{li2025latent}, Monet-7B~\citep{wang2025monet}, and CapImagine~\citep{li2026imaginationhelpsvisualreasoning} (controlled Qwen3-VL-8B re-implementations LVR-8B and Monet-8B under matched budgets are evaluated in Sec.~\ref{subsec:further_analysis} and Appendix~\ref{app:training_cost}).

\begin{table}[t]
\centering
\setlength{\tabcolsep}{4.8pt}
\renewcommand{\arraystretch}{1.08}
\caption{Comparison across 8 vision-centric benchmarks (13{,}266 questions; TextVQA uses fractional-credit VQA scoring, others binary accuracy; external baselines directly cite original papers/official reports, while our runs round unrounded counts, ties reflect identical hit counts, and $\Delta$ reports displayed differences). Best open-source/tool/latent in \textbf{bold}; second-best \secbest{underlined}.}
\label{tab:full_bench}
\resizebox{\textwidth}{!}{%
\begin{tabular}{lcccccccc}
\toprule
\textbf{Model} & \textbf{MMVP} & \textbf{HR-4K} & \textbf{HR-8K} & \textbf{AI2D} & \textbf{MME{-}RW} & \textbf{V$^*$} & \textbf{TextVQA} & \textbf{VisPuz} \\
\midrule
\rowcolor{secclosed}
\multicolumn{9}{l}{\textit{\textcolor{black!75}{Closed{-}source Frontier Models}}} \\
\rowcolor{secclosed!55}
GPT{-}4o~\citep{gpt4o_20240806} & 72.0 & 59.0 & 55.5 & 84.6 & 52.0 & 67.5 & 77.4 & 41.3 \\
\rowcolor{secclosed!55}
Gemini{-}2.0{-}Flash~\citep{comanici2025gemini} & -- & -- & -- & -- & -- & -- & -- & 45.0 \\
\rowcolor{secclosed!55}
Gemini{-}2.5{-}Pro (Thinking)~\citep{comanici2025gemini} & -- & 87.3 & 85.4 & 90.9 & -- & 83.8 & -- & 60.9 \\
\rowcolor{secclosed!55}
GPT{-}5 high~\citep{singh2025openai} & -- & -- & -- & 89.7 & -- & 72.8 & -- & 57.3 \\
\rowcolor{secclosed!55}
GPT{-}5 mini high~\citep{singh2025openai} & -- & 78.6 & 74.4 & 88.2 & -- & 78.6 & -- & 59.3 \\
\rowcolor{secclosed!55}
Claude 3.5 Sonnet~\citep{anthropic2024claude35sonnet} & 45.5 & -- & -- & 81.2 & 51.6 & -- & 74.1 & 42.4 \\
\midrule
\rowcolor{secbase}
\multicolumn{9}{l}{\textit{Open{-}source Base VLMs (Qwen3{-}VL{-}8B)}} \\
Qwen3{-}VL{-}8B (Thinking)~\citep{bai2025qwen3vltechnicalreport} & 76.7 & 65.8 & 64.3 & 73.9 & 44.1 & 79.1 & 78.1 & 11.1 \\
Qwen3{-}VL{-}8B (Instruct)~\citep{bai2025qwen3vltechnicalreport} & \secbest{78.7} & 76.8 & 69.5 & \secbest{82.3} & 49.2 & 82.7 & \secbest{83.5} & 19.7 \\
\midrule
\rowcolor{sectool}
\multicolumn{9}{l}{\textit{Explicit Visual Tool{-}Use Models}} \\
PixelReasoner~\citep{pixelreasoner} & 67.0 & 72.9 & 66.9 & -- & 49.7 & 80.1 & -- & -- \\
DeepEyes~\citep{zheng2025deepeyes} & -- & 75.1 & 72.6 & 37.0 & 53.2 & \secbest{83.3} & 40.4 & -- \\
DeepEyesV2~\citep{hong2025deepeyesv2} & -- & \secbest{77.9} & \secbest{73.8} & -- & \textbf{64.9} & 81.8 & -- & -- \\
\midrule
\rowcolor{seclatent}
\multicolumn{9}{l}{\textit{Latent Reasoning Methods}} \\
LVR{-}7B~\citep{li2025latent} & 71.7 & 70.8 & 63.0 & 77.3 & 50.6 & 81.7 & 75.1 & 29.4 \\
Monet{-}7B~\citep{wang2025monet} & -- & 71.0 & 68.0 & -- & 55.5 & \secbest{83.3} & -- & \secbest{35.0} \\
CapImagine~\citep{li2026imaginationhelpsvisualreasoning} & -- & 74.1 & 70.7 & -- & 54.8 & \textbf{85.9} & -- & -- \\
\midrule
\rowcolor{rowours}
\textbf{FMLR{-}8B (Ours)} & \textbf{86.3} & \textbf{78.9} & \textbf{75.5} & \textbf{86.5} & \secbest{58.4} & \textbf{85.9} & \textbf{83.8} & \textbf{36.4} \\
\rowcolor{rowdelta}
$\Delta$ \textit{vs.\ Qwen3{-}VL{-}8B (Instruct)} & \gain{+7.6} & \gain{+2.1} & \gain{+6.0} & \gain{+4.2} & \gain{+9.2} & \gain{+3.2} & \gain{+0.3} & \gain{+16.7} \\
\bottomrule
\end{tabular}%
}
\end{table}

\subsection{Main Results}
\label{subsec:main_results}
Table~\ref{tab:full_bench} evaluates FMLR-8B across all eight vision-centric benchmarks. Against the strongest Qwen3-VL-8B base model (Instruct, 67.79\% macro), FMLR-8B reaches \textbf{73.95\%} macro accuracy (\gain{+6.16} points), improving every benchmark---most notably MMVP (\gain{+7.6}), HRBench-8K (\gain{+6.0}), MME-RealWorld (\gain{+9.2}), and VisualPuzzles (\gain{+16.7})---while surpassing Qwen3-VL-8B Thinking by \gain{+12.33} macro points with only 9.0 output tokens per query.

Without any test-time image cropping or external tool calls, FMLR-8B outperforms PixelReasoner and DeepEyes on all shared benchmarks and exceeds DeepEyesV2 on HRBench-4K (78.9 vs.\ 77.9), HRBench-8K (75.5 vs.\ 73.8), and V$^*$ (85.9 vs.\ 81.8). Among latent reasoning methods, FMLR-8B beats LVR-7B and Monet-7B everywhere and ties CapImagine on V$^*$ (85.9) while leading by +3.6 to +4.8 points on high-resolution and real-world splits using only $1.74$ adaptive latent steps (controlled Qwen3-VL-8B comparisons against LVR-8B and Monet-8B under matched budgets appear in Sec.~\ref{subsec:further_analysis} and App.~\ref{app:training_cost}). Appendix~\ref{sec:generalization} further confirms consistent gains on InternVL3.5-8B (up to \gain{+8.7}) and Qwen3-VL-4B (up to \gain{+9.8}) using the exact same precomputed fused targets.

\subsection{Ablation Studies}
\label{subsec:ablation}

Table~\ref{tab:ablation_merged} ablates supervision quality, explicit versus latent reasoning forms, and RL objectives across all 13{,}266 questions. Figure~\ref{fig:reward_and_adaptive_k} (detailed in Appendix~\ref{subsec:reward_ablation_app}, Table~\ref{tab:reward_detailed}) then examines how MSL-GRPO's three reward components shape accuracy and difficulty-adaptive latent depth from the exact same Stage-1 initialization.

\begin{table*}[t]
\centering
\footnotesize
\setlength{\tabcolsep}{3.6pt}
\caption{Ablation on Qwen3-VL-8B across 8 benchmarks (13{,}266 questions; TextVQA uses official fractional-credit VQA scoring, others binary accuracy; Macro, Mean $K$, and Tok are unweighted benchmark means). Best accuracy per column in \textbf{bold}; second-best \secbest{underlined}.}
\label{tab:ablation_merged}
\renewcommand{\arraystretch}{1.08}
\resizebox{\textwidth}{!}{%
\begin{tabular}{l cccccccc >{\columncolor{colmacro}}c rr}
\toprule
\textbf{Setting} & \textbf{MMVP} & \textbf{HR-4K} & \textbf{HR-8K} & \textbf{AI2D} & \textbf{MME-RW} & \textbf{V$^*$} & \textbf{TextVQA} & \textbf{VisPuz} & \textbf{Macro} & \textbf{Mean $K$} & \textbf{Tok} \\
\midrule
\rowcolor{secbase}
\multicolumn{12}{l}{\textit{Base models}} \\
Qwen3-VL-8B-Instruct & 78.67 & 76.75 & 69.50 & 82.25 & 49.19 & 82.72 & 83.53 & 19.69 & 67.79 & --- & 265.0 \\
Qwen3-VL-8B-Thinking & 76.67 & 65.75 & 64.25 & 73.90 & 44.14 & 79.06 & 78.07 & 11.13 & 61.62 & --- & 422.8 \\
\midrule
\rowcolor{sectool}
\multicolumn{12}{l}{\textit{Explicit CoT supervision (same image--question pairs)}} \\
+ Visual CoT SFT & 78.33 & 78.25 & 70.12 & 82.12 & 49.35 & 84.82 & 83.55 & 23.12 & 68.71 & --- & 94.2 \\
+ Auto-CoT & 77.00 & 75.62 & 68.12 & 81.83 & 49.50 & 80.63 & 86.81 & 22.43 & 67.74 & --- & 143.3 \\
+ Refine CoT & 80.00 & 76.00 & 69.25 & 82.97 & 49.40 & 84.29 & \textbf{87.21} & 20.80 & 68.74 & --- & 126.8 \\
\midrule
\rowcolor{sectool}
\multicolumn{12}{l}{\textit{Matched-data explicit supervision (adds ZebraCoT)}} \\
+ Visual CoT SFT + ZebraCoT SFT & 79.00 & 73.62 & 67.25 & 79.44 & 48.93 & \textbf{85.86} & 82.98 & 30.48 & 68.45 & --- & 22.8 \\
+ Refine CoT SFT + ZebraCoT SFT & 79.33 & 73.25 & 68.12 & 82.55 & 45.13 & \secbest{85.34} & 82.77 & 30.99 & 68.44 & --- & 18.4 \\
+ Refine CoT SFT + ZebraCoT GRPO & 81.67 & 77.12 & 69.62 & 83.68 & 49.56 & 84.29 & \secbest{86.97} & 20.55 & 69.18 & --- & 120.6 \\
\midrule
\rowcolor{secmatch}
\multicolumn{12}{l}{\textit{Latent form and optimization (controlled comparison)}} \\
Non-latent CoT + GRPO & 78.67 & 77.12 & 68.88 & 82.35 & 49.24 & 83.25 & 86.62 & 20.55 & 68.33 & --- & 149.0 \\
+ Separate Latent (SFT, 10k matched) & 66.67 & 72.25 & 66.38 & 83.06 & 44.82 & 80.10 & 67.12 & 34.76 & 64.39 & 5.27 & 33.9 \\
+ Separate Latent + MSL-GRPO (10k/2.4k) & 78.00 & 73.62 & 69.50 & 84.84 & 48.31 & 80.63 & 74.93 & \secbest{36.56} & 68.30 & 1.04 & 10.7 \\
+ Fused Latent (SFT, 10k matched) & 78.67 & 75.62 & 70.38 & 84.84 & 49.77 & 84.29 & 81.14 & 36.30 & 70.13 & 1.48 & 10.5 \\
+ Fused Latent (SFT, 70k Stage-1) & 79.00 & 77.62 & 74.62 & 84.10 & 53.31 & \secbest{85.34} & 82.83 & 35.45 & 71.53 & 1.00 & 8.7 \\
+ Fused Latent + GRPO ($R=C$, 70k/20k) & \secbest{83.00} & \secbest{78.50} & \secbest{75.38} & \secbest{86.40} & \textbf{58.62} & \secbest{85.34} & 83.84 & \textbf{36.64} & \secbest{73.47} & 2.30 & 9.6 \\
\midrule
\rowcolor{rowours}
\textbf{FMLR-8B (Fused Latent + MSL-GRPO, 70k/20k)} & \textbf{86.33} & \textbf{78.88} & \textbf{75.50} & \textbf{86.46} & \secbest{58.42} & \textbf{85.86} & 83.77 & 36.39 & \textbf{73.95} & 1.74 & 9.0 \\
\bottomrule
\end{tabular}%
}
\end{table*}

\begin{figure*}[t]
\centering
\includegraphics[width=0.83\textwidth]{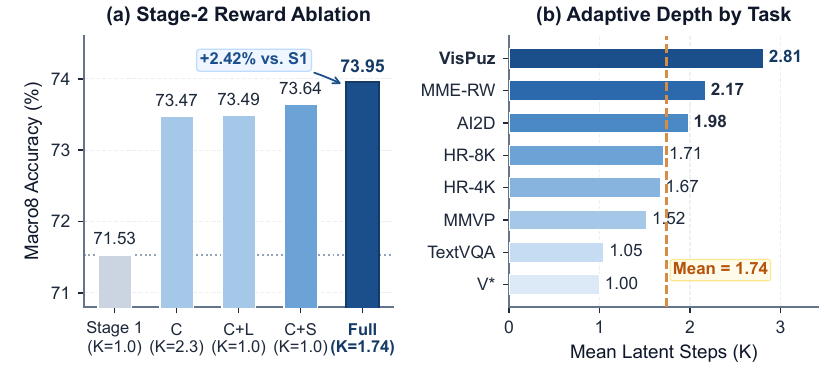}
\caption{\textbf{Stage-2 MSL-GRPO reward synergy and difficulty-aware latent allocation.} (a) Jointly optimizing correctness $C$, early sufficiency $S$, and latent cost $L$ reaches the Pareto sweet spot (\textbf{73.95\%}, $K=1.74$), avoiding both unregularized rollout drift ($R=C$, $K=2.30$) and single-step over-compression ($C+L$ / $C+S$, $K\approx 1.00$). (b) At test time, FMLR-8B automatically scales latent depth with task complexity from direct perception/OCR ($K=1.00$--$1.05$) to abstract visual puzzles ($K=2.81$).}
\label{fig:reward_and_adaptive_k}
\end{figure*}

\paragraph{Supervision quality and fused vs.\ separate latent structure.}
Bidirectional verification and trace refinement (\texttt{+ Refine CoT}, 68.74\%) recover the degradation caused by noisy \texttt{+ Auto-CoT} traces (67.74\%), yet explicit CoT + GRPO variants still cap at 69.18\% while emitting 120.6--149.0 tokens. Moving reasoning into latent space with fused targets lifts Stage-1 accuracy to 71.53\% at just 8.7 tokens. Under matched 10k/2.4k budgets, fused latents beat alternating crop-and-text \texttt{+ Separate Latent} by \gain{+5.74} points in Stage~1 (70.13\% vs.\ 64.39\%, \textbf{72\% fewer steps}: $K=1.48$ vs.\ $5.27$) and \gain{+3.70} after MSL-GRPO (72.00\% vs.\ 68.30\%; App.~\ref{app:training_cost}), while full 70k/20k training reaches \textbf{73.95\%} (\gain{+5.65} above separate-latent RL).

\paragraph{Reward synergy and difficulty-aware depth.}
MSL-GRPO improves Stage-1 across \textbf{all eight benchmarks} (71.53\% $\rightarrow$ 73.95\%). As shown in Fig.~\ref{fig:reward_and_adaptive_k}(a) (per-benchmark breakdown in Appendix~\ref{subsec:reward_ablation_app}, Table~\ref{tab:reward_detailed}), correctness alone ($C$, 73.47\%) lets trajectories drift to $K=2.30$, whereas adding only $L$ (73.49\%) or only $S$ (73.64\%) collapses stopping to $K\approx 1.00$ and limits fine-grained perception (MMVP 83.33\%--83.67\%). Combining $C+S+L$ yields \textbf{73.95\%} macro accuracy ($-$24\% steps vs.\ $C$) and wins paired head-to-head comparisons against every subset (+287/$-$282 vs.\ $C$, +309/$-$284 vs.\ $C+L$, +325/$-$298 vs.\ $C+S$), while scaling $K$ smoothly with benchmark difficulty from $1.00$ on V$^*$ to $2.81$ on VisualPuzzles (Fig.~\ref{fig:reward_and_adaptive_k}b).

\subsection{Further Analysis}
\label{subsec:further_analysis}

\begin{figure*}[t]
\centering
\includegraphics[width=0.81\textwidth]{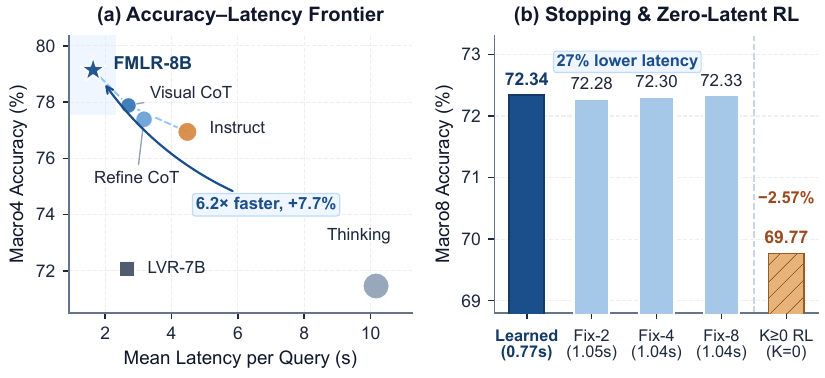}
\caption{\textbf{Inference efficiency frontier and stopping control.} (a) On one 8-NPU node ($N=2{,}091$, 4MP), FMLR-8B leads the accuracy--latency--token frontier (\textbf{79.14\%} Macro4, \textbf{1.634\,s}; \textbf{6.2$\times$} faster than Thinking, \textbf{1.63$\times$} faster than LVR-7B). (b) Across 13{,}266 items at 4MP, learned stopping beats Fixed-2/4/8 (\textbf{27\% faster}), while $\min K=0$ RL collapses 99.99\% to $K=0$ (\drop{$-$2.57\%}).}
\label{fig:efficiency_and_stopping}
\end{figure*}

\paragraph{Accuracy--latency--token Pareto frontier.}
To ensure fair single-stream timing without memory overflow across long-trace explicit reasoners and $K=8$ latent baselines, we benchmark six models back-to-back on an identical dedicated 8-NPU node under a matched 4MP pixel cap (\texttt{batch\_size = 1}, synchronized timers, $N=2{,}091$; Fig.~\ref{fig:efficiency_and_stopping}a and Appendix~\ref{app:implementation}, Tables~\ref{tab:accuracy_vs_tokens_paired} and~\ref{tab:runtime_limits}). Under this identical hardware and visual token budget, FMLR-8B ranks \textbf{first in Macro4 accuracy (79.14\%)}, \textbf{first in compactness (9.35 question-weighted / 9.22 macro sequence tokens; 3.02 answer tokens)}, and \textbf{first in wall-clock speed (1.634\,s mean; 2.329\,s P95)}---running \textbf{6.2$\times$ faster} than Thinking (10.168\,s), \textbf{2.7$\times$ faster} than Instruct (4.476\,s), and \textbf{1.63$\times$ faster} than LVR-7B (2.660\,s, fixed $K=8.0$, \gain{+7.07} Macro4 points) with zero truncations.

\paragraph{Adaptive stopping vs.\ fixed budgets and zero-latent RL collapse.}
At matched 4MP across all 13{,}266 items (Fig.~\ref{fig:efficiency_and_stopping}b; full metrics in Appendix~\ref{subsec:stopping_appendix}), learned stopping ($K\in[1,8]$, macro mean $K=2.38$, question-weighted $K=2.29$: 26.4\% at $K=1$, 18.2\% at $K=2$, 55.4\% at $K=3$) achieves \textbf{72.34\%} Macro8 at \textbf{0.771\,s}, beating \texttt{Fixed-2} (72.28\%, 1.052\,s), \texttt{Fixed-4} (72.30\%, 1.044\,s), and \texttt{Fixed-8} (72.33\%, 1.039\,s) in both accuracy and speed (\textbf{26\%--27\% lower latency}), and naturally retains $K\ge 1$ when $K=0$ is unlocked at test time (72.35\%, 0.767\,s). Conversely, permitting $\min K=0$ during RL causes \textbf{99.99\%} collapse to $K=0$ under length penalty and drops Macro8 to \textbf{69.77\%} (\drop{$-$2.57} points), confirming why $\min K=1$ (Sec.~\ref{subsec:stage2_mslgrpo}) is essential.

\paragraph{Fine-grained profile, matched-budget 8B paradigms, and mechanistic analyses.}
In Appendix~\ref{subsec:failure} (Fig.~\ref{fig:finegrained_and_matched}a, Table~\ref{tab:failure_modes}), FMLR-8B beats base and explicit-CoT models on every VisualPuzzles category (\gain{+20.50} over Instruct on deductive; \gain{+19.59} on spatial) and both MME-RealWorld splits (62.45\% perception; 52.13\% reasoning). Under matched 10k/2.4k Stage-1/2 budgets on Qwen3-VL-8B (100 Stage-1 and 30 Stage-2 updates; Appendix~\ref{app:training_cost}, Fig.~\ref{fig:finegrained_and_matched}b, Tables~\ref{tab:matched_latent_baselines}--\ref{tab:matched_training_cost}), FMLR-8B leads Stage~1 (\textbf{70.13\%} at $K=1.48$ vs.\ 67.94\%/67.90\% at $K=8$) and Stage~2 (\textbf{72.00\%} at $K=1$ vs.\ 69.68\%/69.43\% for LVR/Monet-8B). Appendix~\ref{sec:latent_analysis} examines latent geometry (Fig.~\ref{fig:latent_cross_sim}), perturbation sensitivity (Fig.~\ref{fig:perturb_and_tau}a), $\tau$ robustness (Fig.~\ref{fig:perturb_and_tau}b), and target-encoder crop sensitivity (Table~\ref{tab:crop_encoding}).

\section{Conclusion}

We propose Fused Multi-Latent Reasoning (FMLR), a latent-space reasoning framework that uses fused vision-language embeddings to construct informative multimodal reasoning units. Stage~1 adapts fused step-level representations into latent states, preserving semantic intent, visual evidence, and cross-modal grounding. Stage~2 uses Minimum-Sufficient Latent GRPO (MSL-GRPO) to optimize answer correctness, early sufficiency, and latent reasoning length, with explicit stopping and a cost for each generated latent unit. We construct FMLR-400K-SFT and FMLR-510K-EMB to support multimodal reasoning supervision and fused embedding adaptation. Experiments on vision-centric benchmarks show stronger reasoning accuracy with fewer output tokens than explicit-reasoning baselines. Under the same Qwen3-VL-8B backbone and matched data budget, fused supervision outperforms separate latent supervision, confirming the value of combining semantic and visual evidence per unit. Additional backbone-family and scale experiments verify transferability. Because FMLR depends on fused-supervision quality, future work can explore broader adaptation across embedding models, backbones, and scales.

\clearpage
\subsection*{Ethics Statement}
This work studies latent multimodal reasoning using publicly available vision-language benchmarks. Latent reasoning is less transparent than explicit chains of thought, so we discuss the resulting need for careful evaluation and human oversight in the Broader Impacts section of the appendix.

\subsection*{Reproducibility Statement}
The main text presents the method and experimental setup. Code and datasets will be released upon acceptance.

\subsection*{AI Use Statement}
We used AI-based assistants for minor coding support and for language polishing. All AI-assisted content was reviewed and verified by the authors, who take full responsibility for the final text, claims, and results.

\small
\bibliographystyle{iclr2027_conference}
\bibliography{references}

\newpage
\appendix

\section{Latent Representation and Mechanistic Analysis}
\label{sec:latent_analysis}

This appendix provides the per-benchmark Stage-2 reward ablation and investigates the internal geometry, perturbation sensitivity, sufficiency-threshold robustness, fine-grained category behavior, and target-encoder crop sensitivity of FMLR across Stage~1 and Stage~2.

\subsection{Per-Benchmark Stage-2 Reward Ablation}
\label{subsec:reward_ablation_app}

Table~\ref{tab:reward_detailed} reports the full per-benchmark accuracy, mean latent steps, and mean output tokens corresponding to Fig.~\ref{fig:reward_and_adaptive_k}(a) across all 13{,}266 evaluation questions.

\begin{table}[htbp]
\centering
\small
\setlength{\tabcolsep}{5.5pt}
\renewcommand{\arraystretch}{1.10}
\caption{Controlled Stage-2 reward ablation across 8 benchmarks (13{,}266 questions) from identical Stage-1 initialization and data. Best in \textbf{bold}; second-best \secbest{underlined}.}
\label{tab:reward_detailed}
\begin{adjustbox}{max width=\linewidth}
\begin{tabular}{l r rrrr >{\columncolor{rowours}}r}
\toprule
\textbf{Benchmark} & \textbf{Questions} & \textbf{Stage-1 SFT} & \textbf{$C$} & \textbf{$C+L$} & \textbf{$C+S$} & \textbf{Full ($C+S+L$)} \\
\midrule
MMVP & 300 & 79.00 & 83.00 & 83.33 & \secbest{83.67} & \textbf{86.33} \\
HRBench-4K & 800 & 77.62 & 78.50 & 78.38 & \secbest{78.62} & \textbf{78.88} \\
HRBench-8K & 800 & 74.62 & \secbest{75.38} & \secbest{75.38} & \secbest{75.38} & \textbf{75.50} \\
AI2D & 3{,}088 & 84.10 & \secbest{86.40} & 86.08 & 85.72 & \textbf{86.46} \\
MME-RealWorld-Lite & 1{,}919 & 53.31 & 58.62 & \secbest{58.68} & \textbf{59.20} & 58.42 \\
V$^*$ & 191 & \secbest{85.34} & \secbest{85.34} & \textbf{85.86} & \textbf{85.86} & \textbf{85.86} \\
TextVQA & 5{,}000 & 82.83 & \textbf{83.84} & 83.73 & 83.55 & \secbest{83.77} \\
VisualPuzzles & 1{,}168 & 35.45 & \secbest{36.64} & 36.47 & \textbf{37.16} & 36.39 \\
\midrule
\rowcolor{colmacro}
\textbf{Eight-benchmark macro (\%)} & 13{,}266 & 71.53 & 73.47 & 73.49 & \secbest{73.64} & \textbf{73.95} \\
Mean latent steps ($K$) & --- & 1.00 & 2.30 & 1.00 & 1.01 & 1.74 \\
Mean output tokens & --- & 8.7 & 9.6 & 8.3 & 8.4 & 9.0 \\
\bottomrule
\end{tabular}
\end{adjustbox}
\end{table}

\subsection{Representation Non-Collapse}
\label{subsec:collapse}

\begin{figure}[htbp]
\centering
\includegraphics[width=\linewidth]{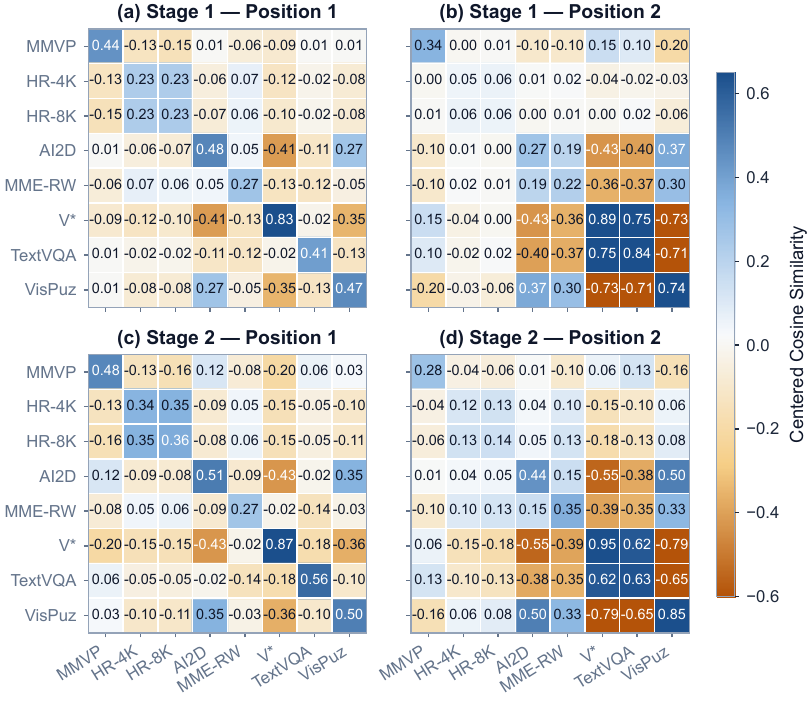}
\caption{Within- and cross-benchmark centered cosine similarity at Latent Position~1 and Position~2 under \texttt{Fixed-2} ($K=2$) for Stage~1 Fused-Latent Alignment (top; mean within-question Pos1--Pos2 cosine $=0.3887$ over all 900 items, $0.3836$ over the 800 main-benchmark items) and Stage~2 MSL-GRPO (bottom; $=0.5581$ over 900 items, $0.5553$ over 800 items). Each $8\times 8$ heatmap uses 800 items from the eight displayed benchmarks (100 each, excluding MMStar): unit-normalized states are mean-centered per position and re-normalized, with diagonal cells averaging distinct within-benchmark pairs (excluding self-pairs). Heatmap colors saturate below $-0.60$ and above $+0.65$, while cell labels display two-decimal values.}
\label{fig:latent_cross_sim}
\end{figure}

To examine whether sequential continuous latent transitions degenerate into identical representations without confounding differences in adaptive stopping length (since Stage~1 defaults to $K=1.00$ under free stopping), we unroll both Stage~1 and Stage~2 under a controlled two-step trajectory (\texttt{Fixed-2}, $K=2$) across a 900-item stratified panel (100 samples each from the eight main benchmarks plus MMStar). We compare the emitted hidden state at Latent Position~1 (from \texttt{<latent\_start>} prior to injection) and Latent Position~2 (after the first continuous latent injection) via within-question sequential cosine similarity over all 900 items and centered cross-benchmark cosine similarity over the 800 items of the eight displayed benchmarks (Fig.~\ref{fig:latent_cross_sim}). Within the same question, the mean cosine similarity between Step~1 and Step~2 is \textbf{0.3887} in Stage~1 and \textbf{0.5581} in Stage~2 (or \textbf{0.3836} and \textbf{0.5553} on the 800 main-benchmark items), with every individual item below $0.81$. Even after subtracting each position's global mean to remove shared positional shifts, same-question cross-position similarity remains reliably above same-benchmark cross-question pairs ($p<10^{-3}$), ruling out trivial constant-vector collapse. Furthermore, centering the 800 unit-normalized vectors at each position reveals task-dependent structure that sharpens on several benchmark pairs after MSL-GRPO: high-resolution perception benchmarks (HRBench-4K and HRBench-8K) increase their Position~1 cross-similarity from $0.23$ in Stage~1 to $0.35$ in Stage~2, while diagram and abstract reasoning benchmarks (AI2D and VisualPuzzles) increase from $0.27$ to $0.35$ at Position~1 and from $0.37$ to $0.50$ at Position~2 (with overall mean diagonal-minus-off-diagonal separation rising from $0.48$ to $0.55$ at Position~1 and from $0.48$ to $0.53$ at Position~2).

\subsection{Effect of Latent Perturbations}
\label{subsec:perturb}

\begin{figure}[htbp]
\centering
\includegraphics[width=\linewidth]{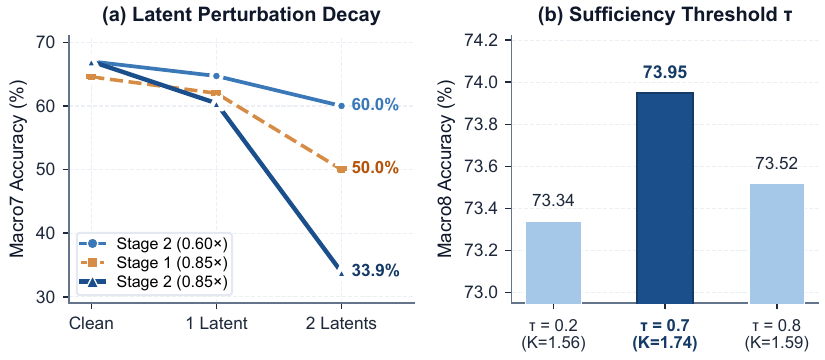}
\caption{\textbf{Perturbation sensitivity and early-sufficiency threshold robustness.} (a) Injecting calibrated Gaussian state/KV noise into 1 or 2 latent steps monotonically degrades 700-item macro accuracy across both Stage~1 and Stage~2. (b) Sweeping $\tau\in\{0.2, 0.7, 0.8\}$ under identical training confirms that $\tau=0.7$ achieves optimal Macro8 (\textbf{73.95\%}) and perception accuracy.}
\label{fig:perturb_and_tau}
\end{figure}

Using the same controlled two-step rollout (\texttt{Fixed-2}, $K=2$) to compare matched latent positions across stages, we evaluate sensitivity to intermediate latent-state perturbations over 700 questions (100 samples each from MMVP, V$^*$, HRBench-4K, HRBench-8K, MME-RealWorld-Lite, MMStar, and VisualPuzzles) by injecting calibrated Gaussian state/KV perturbations into one or both latent positions during inference (Fig.~\ref{fig:perturb_and_tau}a and Table~\ref{tab:latent_perturb}). Across the evaluated Stage-1 strong ($0.85\times$) and Stage-2 moderate ($0.60\times$) and strong ($0.85\times$) regimes, corrupting more latent positions degrades macro accuracy monotonically: Stage~1 drops from \textbf{64.57\%} to \textbf{62.00\%} (1 latent) and \textbf{50.00\%} (2 latents) at $0.85\times$, while Stage~2 drops from \textbf{67.00\%} to \textbf{64.71\%} and \textbf{60.00\%} at $0.60\times$ and to \textbf{60.43\%} and \textbf{33.86\%} at $0.85\times$, indicating that downstream answer generation is sensitive to corruption along multi-step latent trajectories.

\begin{table}[htbp]
\centering
\small
\setlength{\tabcolsep}{4.5pt}
\caption{Effect of injecting calibrated Gaussian perturbations into 1 or 2 latent transitions across 700 samples (100 per benchmark). Accuracy (\%).}
\label{tab:latent_perturb}
\resizebox{\textwidth}{!}{%
\begin{tabular}{l >{\columncolor{sectool!65}}c cc >{\columncolor{rowdelta}}c cc >{\columncolor{rowdelta}}c cc}
\toprule
& \multicolumn{3}{c}{\textbf{Stage 1 ($0.85\times$ noise)}} & \multicolumn{3}{c}{\textbf{Stage 2 ($0.60\times$ moderate noise)}} & \multicolumn{3}{c}{\textbf{Stage 2 ($0.85\times$ strong noise)}} \\
\cmidrule(lr){2-4} \cmidrule(lr){5-7} \cmidrule(lr){8-10}
\textbf{Benchmark} & Clean & 1 Latent & 2 Latents & Clean & 1 Latent & 2 Latents & Clean & 1 Latent & 2 Latents \\
\midrule
MMVP    & 76.0 & 73.0 & 45.0 & 81.0 & 73.0 & 58.0 & 81.0 & 60.0 & 20.0 \\
V$^*$   & 85.0 & 84.0 & 74.0 & 84.0 & 83.0 & 83.0 & 84.0 & 77.0 & 52.0 \\
HR-4K   & 68.0 & 68.0 & 67.0 & 68.0 & 67.0 & 68.0 & 68.0 & 65.0 & 49.0 \\
HR-8K   & 63.0 & 62.0 & 50.0 & 64.0 & 63.0 & 62.0 & 64.0 & 63.0 & 40.0 \\
MME-RW  & 60.0 & 57.0 & 43.0 & 62.0 & 61.0 & 57.0 & 62.0 & 59.0 & 30.0 \\
MMStar  & 67.0 & 61.0 & 47.0 & 69.0 & 68.0 & 60.0 & 69.0 & 65.0 & 27.0 \\
VisPuz  & 33.0 & 29.0 & 24.0 & 41.0 & 38.0 & 32.0 & 41.0 & 34.0 & 19.0 \\
\midrule
\rowcolor{rowours}
\textbf{Macro (700)} & \textbf{64.57} & 62.00 & \drop{50.00} & \textbf{67.00} & 64.71 & \drop{60.00} & \textbf{67.00} & 60.43 & \drop{33.86} \\
\bottomrule
\end{tabular}%
}
\end{table}

\subsection{Sufficiency-Threshold Sensitivity}
\label{subsec:tau}

Figure~\ref{fig:perturb_and_tau}(b) and Table~\ref{tab:tau_sensitivity} evaluate sensitivity to the sufficiency threshold $\tau\in\{0.2,0.7,0.8\}$ in Eq.~\eqref{eq:sufficiency} under strictly identical Stage-1 initialization, training data, MSL-GRPO trainer, and evaluation protocol across all 13{,}266 questions. A loose threshold ($\tau=0.2$) grants early-sufficiency bonuses prematurely ($K=1.56$), reducing accuracy on visually demanding benchmarks such as MMVP (83.00\%) and lowering Macro8 to 73.34\%. Conversely, an overly strict threshold ($\tau=0.8$) withholds sufficiency credit on moderately confident prefixes (73.52\%, $K=1.59$). The default $\tau=0.7$ achieves the highest overall Macro8 (\textbf{73.95\%}) at $K=1.74$ latent steps.

\begin{table}[htbp]
\centering
\small
\setlength{\tabcolsep}{4pt}
\caption{Sensitivity of FMLR-8B to the early-sufficiency threshold $\tau$ under identical Stage-2 training and evaluation across 8 benchmarks (13{,}266 questions). Best accuracy per column in \textbf{bold}; second-best \secbest{underlined}.}
\label{tab:tau_sensitivity}
\resizebox{\textwidth}{!}{%
\begin{tabular}{l cccccccc >{\columncolor{colmacro}}c rr}
\toprule
\textbf{Setting} & \textbf{MMVP} & \textbf{HR-4K} & \textbf{HR-8K} & \textbf{AI2D} & \textbf{MME-RW} & \textbf{V$^*$} & \textbf{TextVQA} & \textbf{VisPuz} & \textbf{Macro8} & \textbf{Mean $K$} & \textbf{Tok} \\
\midrule
$\tau=0.2$ (loose)  & 83.00 & 78.38 & 75.12 & \secbest{86.17} & \textbf{58.78} & \secbest{85.34} & \textbf{83.85} & \secbest{36.04} & 73.34 & 1.56 & 9.0 \\
$\tau=0.8$ (strict) & \secbest{84.33} & \secbest{78.75} & \textbf{75.75} & 86.08 & 57.79 & \secbest{85.34} & \secbest{83.77} & \textbf{36.39} & \secbest{73.52} & 1.59 & 8.9 \\
\rowcolor{rowours}
\textbf{FMLR-8B ($\tau=0.7$, default)} & \textbf{86.33} & \textbf{78.88} & \secbest{75.50} & \textbf{86.46} & \secbest{58.42} & \textbf{85.86} & \secbest{83.77} & \textbf{36.39} & \textbf{73.95} & 1.74 & 9.0 \\
\bottomrule
\end{tabular}%
}
\end{table}

\subsection{Fine-Grained Category and Failure-Mode Breakdown}
\label{subsec:failure}

\begin{figure}[htbp]
\centering
\includegraphics[width=\textwidth]{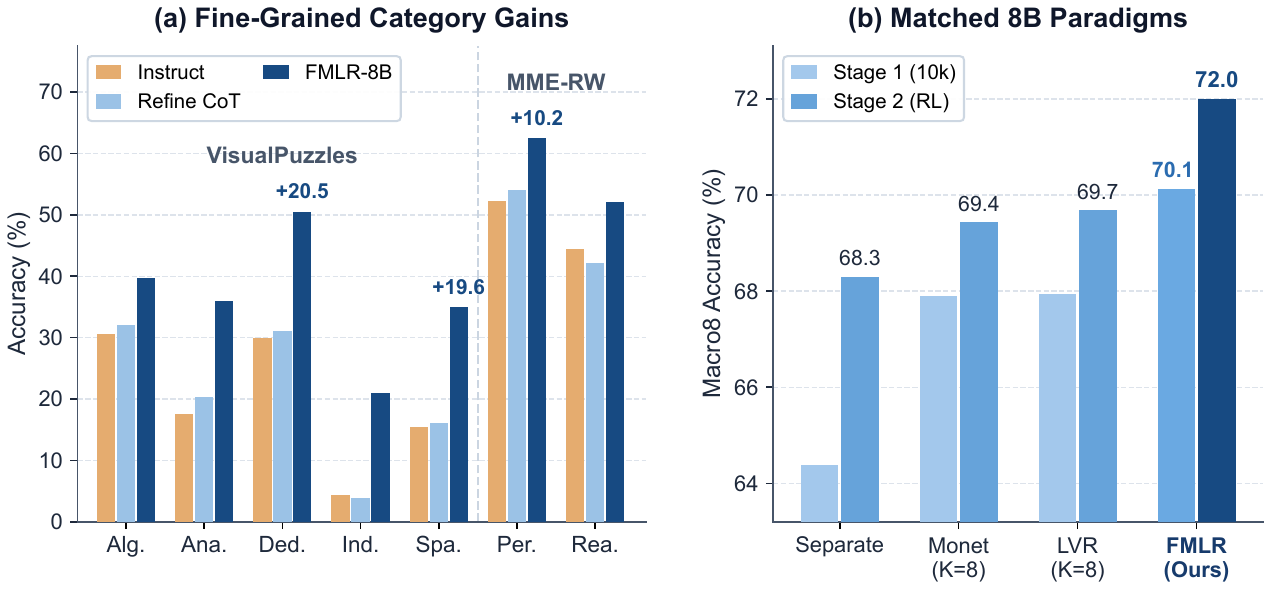}
\caption{\textbf{Fine-grained reasoning advantages and matched-budget 8B paradigm comparison.} (a) FMLR-8B expands the performance envelope across \emph{all five} VisualPuzzles reasoning categories and both MME-RealWorld-Lite perception and reasoning splits. (b) Under identical Qwen3-VL-8B initialization, shared 10k Stage-1 pool (100 updates), and shared 2.4k Stage-2 RL pool (30 updates), FMLR-8B outperforms Separate-Latent-8B, Monet-8B, and LVR-8B in both stages while requiring \textbf{82\%--88\% fewer latent steps} than $K=8$ baselines.}
\label{fig:finegrained_and_matched}
\end{figure}

Table~\ref{tab:failure_modes} (visualized in Fig.~\ref{fig:finegrained_and_matched}a) decomposes performance across the five reasoning categories of VisualPuzzles (algorithmic, analogical, deductive, inductive, and spatial) and the perception versus reasoning splits of MME-RealWorld-Lite. Explicit token-space baselines suffer from verbose generation and frequent context truncation on abstract visual puzzles (19.69\% for Instruct, 11.13\% for Thinking, and 20.80\% for Refine CoT). In contrast, Stage-1 Fused Latent SFT jumps to 35.45\% on VisualPuzzles, and Stage-2 FMLR-8B reaches \textbf{36.39\%}, outperforming all base and explicit-CoT models across \emph{every single reasoning category}---including \gain{+20.50} points over Instruct on deductive puzzles (50.50\% vs.\ 30.00\%) and \gain{+19.59} points on spatial reasoning (34.97\% vs.\ 15.38\%)---while simultaneously achieving the best scores on both MME-RealWorld-Lite perception (\textbf{62.45\%}) and reasoning (\textbf{52.13\%}, overall \textbf{58.42\%} vs.\ 49.19\% for Instruct). Within VisualPuzzles, open-ended inductive rule discovery (21.05\%--25.84\%, though nearly $5\times$ higher than Instruct's 4.31\%) remains harder than deductive or algorithmic tasks, motivating future work on hybrid latent--symbolic reasoning.

\begin{table}[htbp]
\centering
\small
\setlength{\tabcolsep}{4pt}
\caption{Fine-grained category breakdown (accuracy \%; best per column in \textbf{bold}, second-best \secbest{underlined}). Left: VisualPuzzles by reasoning category ($N=262, 211, 200, 209, 286$; total $1{,}168$). Right: MME-RealWorld-Lite perception and reasoning splits ($N=1{,}169$ and $750$; total $1{,}919$).}
\label{tab:failure_modes}
\resizebox{\textwidth}{!}{%
\begin{tabular}{l >{\columncolor{colmacro}}c ccccc c cc >{\columncolor{colmacro}}c}
\toprule
& \multicolumn{6}{c}{\textbf{VisualPuzzles (by reasoning category)}} & & \multicolumn{3}{c}{\textbf{MME-RealWorld-Lite}} \\
\cmidrule(lr){2-7} \cmidrule(l){9-11}
\textbf{Setting} & \textbf{Overall} & \textbf{Alg.} & \textbf{Ana.} & \textbf{Ded.} & \textbf{Ind.} & \textbf{Spa.} & & \textbf{Perception} & \textbf{Reasoning} & \textbf{Overall} \\
\midrule
Qwen3-VL-8B-Instruct & 19.69 & 30.53 & 17.54 & 30.00 & 4.31 & 15.38 & & 52.27 & 44.40 & 49.19 \\
Qwen3-VL-8B-Thinking & 11.13 & 17.56 & 18.01 & 16.00 & 0.96 & 4.20 & & 47.05 & 39.60 & 44.14 \\
+ Visual CoT SFT & 23.12 & 34.35 & 26.54 & 29.50 & 4.31 & 19.58 & & 55.35 & 40.00 & 49.35 \\
+ Auto-CoT & 22.43 & 29.01 & 27.96 & 28.00 & 9.57 & 17.83 & & 53.89 & 42.67 & 49.50 \\
+ Refine CoT & 20.80 & 32.06 & 20.38 & 31.00 & 3.83 & 16.08 & & 54.06 & 42.13 & 49.40 \\
\rowcolor{rowdelta}
+ Fused Latent (Stage-1) & \secbest{35.45} & \secbest{37.02} & \secbest{33.18} & \textbf{51.00} & \textbf{25.84} & \secbest{31.82} & & \secbest{58.60} & \secbest{45.07} & \secbest{53.31} \\
\rowcolor{rowours}
\textbf{FMLR-8B (Final)} & \textbf{36.39} & \textbf{39.69} & \textbf{36.02} & \secbest{50.50} & \secbest{21.05} & \textbf{34.97} & & \textbf{62.45} & \textbf{52.13} & \textbf{58.42} \\
\bottomrule
\end{tabular}%
}
\end{table}

\subsection{Step-Conditioned Visual Crop Encoding}
\label{app:crop_encoding}

To verify that the 4{,}096-dimensional Stage-1 supervision targets produced by the pinned \texttt{Qwen3-VL-Embedding-8B} target encoder respond to step-specific visual crops rather than text alone, we hold the reasoning step text, canvas size, and prompt formatting strictly fixed while comparing paired versus mismatched crops across 95 steps from 32 reference images, alongside 191 zero-text-clue target versus distractor crops on held-out V$^*$ (Table~\ref{tab:crop_encoding}). Across 6 identical-input repetition controls, the pinned local target encoder exhibits \textbf{0.0000} relative $L_2$ drift (strictly deterministic). In contrast, replacing a step's paired crop with a mismatched crop induces a mean relative $L_2$ shift of \textbf{0.5262} (cosine $0.8544$) under fixed step text, and on V$^*$ target versus distractor crops mean cosine drops to \textbf{0.4385}, showing that the target encoder's Stage-1 supervision embeddings vary substantially with local visual regions.

\begin{table}[htbp]
\centering
\small
\caption{Deterministic visual crop sensitivity of the pinned \texttt{Qwen3-VL-Embedding-8B} target encoder.}
\label{tab:crop_encoding}
\begin{adjustbox}{max width=\linewidth}
\begin{tabular}{l r rr}
\toprule
\textbf{Encoding Comparison} & \textbf{Pairs} & \textbf{Mean Relative $L_2$} & \textbf{Mean Cosine} \\
\midrule
\rowcolor{rowdelta}
Identical-input repetition (determinism check) & 6 & \textbf{0.0000} & \textbf{1.0000} \\
Matched vs.\ mismatched crop (fixed step text) & 95 & \textbf{0.5262} & 0.8544 \\
Target vs.\ distractor crop on held-out V$^*$ (zero text clue) & 191 & --- & \textbf{0.4385} \\
\bottomrule
\end{tabular}
\end{adjustbox}
\end{table}

\subsection{Detailed Stopping Sweep and Zero-Latent RL Metrics}
\label{subsec:stopping_appendix}

Table~\ref{tab:stopping_control} provides the complete numerical breakdown corresponding to Fig.~\ref{fig:efficiency_and_stopping}(b) across all 13{,}266 benchmark questions under a controlled 4MP visual budget, comparing learned adaptive stopping against fixed latent schedules and the explicit zero-latent RL ablation ($\min K=0$ permitted during RL).

\begin{table}[htbp]
\centering
\small
\setlength{\tabcolsep}{4.5pt}
\renewcommand{\arraystretch}{1.10}
\caption{Complete metrics for learned adaptive stopping, fixed latent budgets, and explicit zero-latent RL across all 8 benchmarks under the controlled 4MP setting (13{,}266 questions; the 0.01\% shift under unlocked $K{=}0$ reflects a single-item BF16 kernel tie on VisualPuzzles at 0/13{,}266 $K{=}0$ exits).}
\label{tab:stopping_control}
\begin{adjustbox}{max width=\linewidth}
\begin{tabular}{l >{\columncolor{colmacro}}r rrr r}
\toprule
\textbf{Stopping Configuration} & \textbf{Macro8 (\%)} & \textbf{Mean $K$} & \textbf{Gen.\ Tok} & \textbf{Mean / Med.\ / P95 Latency (s)} & \textbf{$K=0$ Rate} \\
\midrule
\rowcolor{sectool}
\multicolumn{6}{l}{\textit{Controlled 4MP stopping sweep (inference budget comparison)}} \\
\rowcolor{rowours}
\textbf{Learned ($K\in[1,8]$, default)} & \secbest{72.34} & 2.38 & 9.61 & \secbest{0.771} / \textbf{0.460} / \secbest{2.203} & 0.00\% \\
\rowcolor{rowdelta}
\textbf{Learned ($K\in[0,8]$, unlocked at eval)} & \textbf{72.35} & 2.38 & 9.61 & \textbf{0.767} / \secbest{0.464} / \textbf{2.160} & 0.00\% \\
Fixed-2 ($K=2$ forced) & 72.28 & 2.00 & 9.23 & 1.052 / 0.612 / 2.528 & 0.00\% \\
Fixed-4 ($K=4$ forced) & 72.30 & 4.00 & 11.22 & 1.044 / 0.603 / 2.459 & 0.00\% \\
Fixed-8 ($K=8$ forced) & 72.33 & 8.00 & 15.22 & 1.039 / 0.665 / 2.405 & 0.00\% \\
\midrule
\rowcolor{secbase}
\multicolumn{6}{l}{\textit{Zero-latent RL ablation (trained with $\min K = 0$ and length penalty)}} \\
Zero-Latent RL --- Learned ($K\in[0,8]$) & \drop{69.77} & 0.00 & 8.41 & 0.759 / 0.436 / 2.239 & \drop{99.99\%} \\
Zero-Latent RL --- Fixed-1 ($K=1$) & \drop{69.33} & 1.00 & 9.50 & 0.782 / 0.462 / 2.261 & 0.00\% \\
\bottomrule
\end{tabular}
\end{adjustbox}
\end{table}

\section{Generalization across Model Families and Scales}
\label{sec:generalization}

These experiments apply the two-stage FMLR recipe, with the same fused embedding targets, to a backbone from a different model family (InternVL3.5-8B) and to a smaller backbone within the Qwen family (Qwen3-VL-4B). The fused targets are reused without re-embedding, and the embedding model is used only offline during training. Tables~\ref{tab:gen_internvl} and \ref{tab:gen_qwen4b} show that FMLR improves over each base model on most benchmarks, so the gains are not tied to a single backbone or scale.

\begin{table}[htbp]
\centering
\small
\setlength{\tabcolsep}{4pt}
\caption{Generalization to a different model family (InternVL3.5-8B) across 8 benchmarks (13{,}266 questions). Accuracy (\%); best in \textbf{bold}, second-best \secbest{underlined}.}
\label{tab:gen_internvl}
\begin{adjustbox}{max width=\linewidth}
\begin{tabular}{l cccccccc}
\toprule
\textbf{Setting} & \textbf{MMVP} & \textbf{HR-4K} & \textbf{HR-8K} & \textbf{AI2D} & \textbf{MME-RW} & \textbf{V$^*$} & \textbf{TextVQA} & \textbf{VisPuz} \\
\midrule
InternVL3.5-8B (w/o think) & 75.3 & 61.9 & 53.2 & 74.8 & 48.5 & 71.2 & 73.9 & 31.1 \\
+ Visual CoT SFT & 73.3 & 65.1 & 55.2 & 79.6 & 47.9 & \secbest{72.3} & 74.5 & \secbest{33.0} \\
+ Refine CoT SFT & 74.7 & 64.1 & 57.5 & 80.0 & 48.9 & 68.1 & \secbest{75.3} & 30.8 \\
+ Refine CoT + GRPO & \secbest{76.0} & \secbest{66.4} & \secbest{59.2} & \textbf{80.4} & \secbest{50.3} & 71.2 & \textbf{75.4} & 30.3 \\
\midrule
\rowcolor{rowours}
\textbf{FMLR-InternVL3.5-8B} & \textbf{78.3} & \textbf{68.4} & \textbf{61.9} & \secbest{80.2} & \textbf{54.0} & \textbf{73.3} & 75.1 & \textbf{35.1} \\
\rowcolor{rowdelta}
$\Delta$ \textit{vs.\ w/o think} & \gain{+3.0} & \gain{+6.5} & \gain{+8.7} & \gain{+5.4} & \gain{+5.5} & \gain{+2.1} & \gain{+1.2} & \gain{+4.0} \\
\bottomrule
\end{tabular}
\end{adjustbox}
\end{table}

\begin{table}[htbp]
\centering
\small
\setlength{\tabcolsep}{4pt}
\caption{Scaling to a smaller backbone (Qwen3-VL-4B) across 8 benchmarks (13{,}266 questions). Accuracy (\%; identical values on small sets such as V$^*$, $N=191$, reflect exact discrete hit-count ties; $\Delta$ from displayed values); best in \textbf{bold}, second-best \secbest{underlined}.}
\label{tab:gen_qwen4b}
\begin{adjustbox}{max width=\linewidth}
\begin{tabular}{l cccccccc}
\toprule
\textbf{Setting} & \textbf{MMVP} & \textbf{HR-4K} & \textbf{HR-8K} & \textbf{AI2D} & \textbf{MME-RW} & \textbf{V$^*$} & \textbf{TextVQA} & \textbf{VisPuz} \\
\midrule
Qwen3-VL-4B-Instruct & 78.7 & \textbf{78.8} & \secbest{74.8} & 80.2 & 46.5 & \secbest{80.6} & 81.0 & 30.5 \\
+ Visual CoT SFT & \secbest{79.0} & 75.8 & 68.5 & 80.4 & \secbest{55.8} & \secbest{80.6} & 81.8 & 27.7 \\
+ Refine CoT SFT & 76.0 & 75.6 & 69.5 & 80.7 & 52.2 & \secbest{80.6} & \textbf{82.7} & 32.1 \\
+ Refine CoT + GRPO & 76.7 & \secbest{76.9} & 72.4 & \secbest{80.8} & 54.0 & \secbest{80.6} & \secbest{82.2} & \secbest{33.3} \\
\midrule
\rowcolor{rowours}
\textbf{FMLR-4B} & \textbf{80.3} & \textbf{78.8} & \textbf{75.6} & \textbf{82.2} & \textbf{56.3} & \textbf{82.7} & 81.6 & \textbf{36.4} \\
\rowcolor{rowdelta}
$\Delta$ \textit{vs.\ Instruct} & \gain{+1.6} & +0.0 & \gain{+0.8} & \gain{+2.0} & \gain{+9.8} & \gain{+2.1} & \gain{+0.6} & \gain{+5.9} \\
\bottomrule
\end{tabular}
\end{adjustbox}
\end{table}

\clearpage
\section{Implementation and Evaluation Details}
\label{app:implementation}
Table~\ref{tab:implementation_settings} summarizes the complete architectural, optimization, and inference settings for Stage-1 fused-latent alignment and Stage-2 MSL-GRPO in \texttt{FMLR-8B}. Each retained reference step supplies one 4{,}096-dimensional fused multimodal target; during both on-policy training and test-time inference, each continuous latent vector is fed autoregressively into the next slot until the stopping policy selects \texttt{</latent\_end>} or reaches budget $B=8$. Across all locally evaluated models, deterministic option/string matching and official 10-annotator TextVQA scoring run first, with temperature-0 \texttt{Qwen3.5-397B-A17B} semantic equivalence fallback only for zero-credit non-letter free-form phrasings (73.94\% strict rule-only vs.\ 73.95\% Macro8 for \texttt{FMLR-8B}).

\begin{table}[htbp]
\centering
\small
\caption{Complete configuration for Stage-1 fused-latent alignment, Stage-2 MSL-GRPO, and inference in \texttt{FMLR-8B}.}
\label{tab:implementation_settings}
\renewcommand{\arraystretch}{1.10}
\begin{tabular}{p{0.28\linewidth}p{0.64\linewidth}}
\toprule
\rowcolor{secclosed}
\textbf{Setting} & \textbf{Configuration} \\
\midrule
\rowcolor{sectool!55}
\multicolumn{2}{l}{\textit{Stage 1: Fused-Latent Alignment}} \\
Training subset & 70{,}365 curated samples ($\approx 13.5\%$ of \mbox{FMLR-510K-EMB}) \\
Alignment unrolling & On-policy recurrent latent unrolling ($1\le N_i\le 6$) matching test-time rollout \\
Slot target & 4{,}096-D fused crop + step-text embedding from \texttt{Qwen3-VL-Embedding-8B} \\
8B / 4B alignment & Direct 4{,}096-D alignment (8B) / 2{,}560-D to 4{,}096-D via LayerNorm + MLP (4B) \\
Stage-1 loss & Answer CE + $\lambda_{\mathrm{align}}=0.15$ (MSE $+0.25$ cosine) + $\lambda_{\mathrm{stop}}=0.15$ stop CE (Eq.~\ref{eq:stage1_alignment}) \\
Stage-1 optimization & Full-parameter AdamW ($\mathrm{lr}\in[4.5\times 10^{-6},8\times 10^{-6}]$, batch size 64, weight decay 0.01, up to 4.0MP) \\
\midrule
\rowcolor{rowdelta}
\multicolumn{2}{l}{\textit{Stage 2: Minimum-Sufficient Latent GRPO (MSL-GRPO)}} \\
Training subset & 20{,}588 non-flat reasoning prompts ($\approx 17.5\%$ of 117K reasoning pool) \\
RL initialization \& policy & Stage-1 fused-latent base; LoRA ($r=64$, $\alpha=128$) on 36-layer LM linear projections and vision--language merger; frozen base reference for KL \\
Rollout \& schedule & $G=8$ rollouts/prompt ($G=6$ at $\ge 3.8$MP), effective batch 16 prompts; AdamW ($\mathrm{lr}\in[9\times 10^{-6},2.5\times 10^{-5}]$, cosine decay to $0.1\times$, weight decay 0.01); PPO clip $\epsilon=0.2$; grad clip 1.0; Best-of-$G$ anchor $\lambda_{\mathrm{pos}}=0.12$ \\
KL and latent exploration & Conditional KL weight $\beta=0.04$ ($0.035$--$0.06$ across stages); Gaussian scale $\sigma=0.35$ (warm-started from $0.45$); rollout temperature $1.0$--$1.05$ \\
Full MSL-GRPO reward & Budget $B=8$, $\min K=1$, continuation shift $b_{\mathrm{cont}}=3.82$ ($k<3$); $\tau=0.70$ ($0.72$ at high-res), $\lambda_{\mathrm{suf}}=0.30$ ($0.25$ at high-res), $\lambda_{\mathrm{len}}=0.05$, false-abstain penalty $\gamma_{\mathrm{abs}}=0.40$ \\
Inference protocol & Deterministic mean latents, greedy stop/answer (cap 64 tokens); high-res $[2{,}408{,}448,\,16{,}777{,}216]$ pixels for main evaluation; controlled 4MP ($[100{,}352,\,4{,}014{,}080]$ pixels) for paired timing and stopping sweeps \\
\bottomrule
\end{tabular}
\end{table}

For the paired inference-efficiency benchmark (Table~\ref{tab:accuracy_vs_tokens_paired}), all six models are evaluated back-to-back on the same dedicated 8-NPU node across the identical 2{,}091 questions (MMVP 300, HRBench-4K 800, HRBench-8K 800, and V$^*$ 191) with batch size 1, BF16 precision, greedy decoding, and an identical visual pixel budget ($[100{,}352,\,4{,}014{,}080]$ pixels). Device-synchronized wall-clock timers record full end-to-end execution from vision encoding through latent rollouts and decoded answer text, excluding one-time model loading and warmup. In Table~\ref{tab:runtime_limits}, both \emph{Full Seq.\ Tok} (all newly appended sequence positions after the prompt, including latent boundary markers, continuous latent steps, answer tokens, and EOS) and \emph{Extracted Ans.\ Tok} (the retokenized final answer text alone) are reported as consistent question-weighted averages across all 2{,}091 queries (for FMLR-8B, the corresponding unweighted macro-average across the four benchmarks is $9.22$ sequence tokens and $K=2.18$). Across all 2{,}091 items, FMLR-8B achieves an adaptive macro mean of $K=2.18$ and a question-weighted mean of $K=2.33$ ($18.9\%$ at $K=1$, $28.9\%$ at $K=2$, $52.2\%$ at $K=3$), with zero hits at the $B=8$ ceiling and zero sequence truncations.

\begin{table}[htbp]
\centering
\footnotesize
\setlength{\tabcolsep}{3.5pt}
\renewcommand{\arraystretch}{1.18}
\caption{Same-hardware accuracy, output length, and synchronized latency across 2{,}091 questions ($\text{batch}=1$, matched 4MP pixel cap). Best in \textbf{bold}; second-best \secbest{underlined}.}
\label{tab:accuracy_vs_tokens_paired}
\begin{adjustbox}{max width=\linewidth}
\begin{tabular}{l cccc >{\columncolor{colmacro}}c rrr r}
\toprule
\multirow{2}{*}{\textbf{Model}} & \multicolumn{4}{c}{\textbf{Accuracy (\%) / Output Tokens}} & \multirow{2}{*}{\textbf{Macro4}} & \multicolumn{3}{c}{\textbf{Latency (s)}} & \multirow{2}{*}{\shortstack{\textbf{Latent}\\\textbf{Steps}}}\\
\cmidrule(lr){2-5}\cmidrule(lr){7-9}
& MMVP & HR-4K & HR-8K & V$^*$ & & Mean & Med. & P95 & \\
\midrule
Qwen3-VL-8B (Instruct) & 78.7 / 73.9 & \secbest{76.8} / 132.7 & 69.6 / 136.8 & 82.7 / \secbest{2.5} & 76.94 & 4.476 & 3.045 & 15.892 & ---\\
Qwen3-VL-8B (Thinking) & 76.7 / 250.1 & 65.8 / 344.2 & 64.4 / 360.3 & 79.1 / 156.1 & 71.46 & 10.168 & 6.541 & 30.133 & ---\\
+ Visual CoT SFT & 78.3 / \secbest{15.9} & \textbf{78.3} / 65.5 & \secbest{70.1} / 58.2 & \secbest{84.8} / \textbf{2.4} & \secbest{77.88} & 2.700 & \secbest{1.751} & 7.512 & ---\\
+ Refine CoT SFT & \secbest{80.0} / 49.0 & 76.0 / 76.2 & 69.3 / 78.8 & 84.3 / 3.0 & 77.39 & 3.169 & 1.919 & 8.168 & ---\\
LVR-7B & 73.0 / 21.5 & 70.1 / \secbest{22.7} & 64.0 / \secbest{22.5} & 81.2 / 20.0 & 72.07 & \secbest{2.660} & 2.847 & \secbest{3.589} & \secbest{8.00}\\
\midrule
\rowcolor{rowours}
\textbf{FMLR-8B (Ours)} & \textbf{83.3} / \textbf{9.9} & 76.4 / \textbf{9.4} & \textbf{71.5} / \textbf{9.4} & \textbf{85.3} / 8.2 & \textbf{79.14} & \textbf{1.634} & \textbf{1.705} & \textbf{2.329} & \textbf{2.18}\\
\bottomrule
\end{tabular}
\end{adjustbox}
\end{table}

\begin{table}[htbp]
\centering
\small
\caption{Question-weighted token breakdown (pooled across all 2{,}091 queries), generation caps, macro/pooled mean $K$, and observed truncations in the same-hardware timing study.}
\label{tab:runtime_limits}
\begin{adjustbox}{max width=\linewidth}
\begin{tabular}{l r rr rr}
\toprule
\textbf{Model} & \textbf{Gen.\ Cap} & \textbf{Full Seq.\ Tok} & \textbf{Extracted Ans.\ Tok} & \textbf{Mean $K$ (Macro / Pooled)} & \textbf{Truncated / 2{,}091} \\
\midrule
Qwen3-VL-8B (Instruct) & 1{,}024 & 113.94 & 112.86 & --- & 99 \\
Qwen3-VL-8B (Thinking) & 1{,}024 & 319.70 & 148.46 & --- & 229 \\
+ Visual CoT SFT & 1{,}024 & 49.84 & 46.27 & --- & 35 \\
+ Refine CoT SFT & 1{,}024 & 66.62 & 65.25 & --- & 68 \\
LVR-7B & 1{,}024 & \secbest{22.22} & \secbest{3.15} & 8.00 / 8.00 & \textbf{0} \\
\rowcolor{rowours}
\textbf{FMLR-8B (Ours)} & 64 & \textbf{9.35} & \textbf{3.02} & \textbf{2.18 / 2.33} & \textbf{0} \\
\bottomrule
\end{tabular}
\end{adjustbox}
\end{table}

\clearpage
\section{Matched-Budget 8B Paradigm Comparison and Training Cost}
\label{app:training_cost}
Tables~\ref{tab:matched_latent_baselines} and~\ref{tab:matched_training_cost} report the full eight-benchmark results and measured wall-clock training times / accelerator device-hours for the controlled 8B latent-reasoning comparison in Fig.~\ref{fig:finegrained_and_matched}(b) on identical 8-device nodes (excluding offline target precomputation and post-training evaluation). Under matched sample pools and update budgets (shared 10{,}000-example Stage-1 pool, 100 updates at global batch 32 = 3{,}200 consumed examples; shared 2{,}400-prompt Stage-2 RL pool, 30 updates at $16\times 6=96$ rollouts/step = 480 prompt groups / 2{,}880 rollouts), Stage-1 fused-latent alignment in FMLR-8B (1.04 device-hours vs.\ 1.20 hours for LVR-8B and 1.22 hours for Monet-8B) reduces wall-clock time by $13\%$--$14\%$ relative to $K=8$ sequential latent baselines because Stage~1 aligns only nonempty reference steps rather than unrolling 8 fixed latent slots per example. In Stage~2, running 30 controlled MSL-GRPO updates from the Stage-1 aligned model ($b_{\mathrm{cont}}=0$, matched 4MP) reaches \textbf{72.00\%} Macro8 (+2.32/+2.57 points over LVR-8B/Monet-8B, winning all eight benchmarks) in 3.95 device-hours ($1{,}778.0$\,s, \textbf{2.0$\times$--2.1$\times$ faster} than LVR-8B/Monet-8B and \textbf{3.0$\times$ faster} than Separate-Latent-8B), as adaptive rollouts unroll far fewer latent transitions than fixed $K=8$ trajectories and prefix sufficiency probing reuses a single visual prefill via KV-cache cropping.

\begin{table}[htbp]
\centering
\footnotesize
\setlength{\tabcolsep}{3.8pt}
\renewcommand{\arraystretch}{1.08}
\caption{Controlled comparison of 8B latent reasoning paradigms on Qwen3-VL-8B across a shared 10k Stage-1 pool (100 updates) and shared 2.4k Stage-2 RL pool (30 updates) on all 8 benchmarks (13{,}266 questions, matched 4MP evaluation; Macro8, Mean $K$, and Tok are unweighted means across benchmarks; TextVQA uses official fractional-credit VQA scoring; tied cells reflect identical discrete hit counts). Best accuracy per stage in \textbf{bold}; second-best \secbest{underlined}.}
\label{tab:matched_latent_baselines}
\resizebox{\textwidth}{!}{%
\begin{tabular}{l cccccccc >{\columncolor{colmacro}}c rr}
\toprule
\textbf{Method} & \textbf{MMVP} & \textbf{HR-4K} & \textbf{HR-8K} & \textbf{AI2D} & \textbf{MME-RW} & \textbf{V$^*$} & \textbf{TextVQA} & \textbf{VisPuz} & \textbf{Macro8} & \textbf{Mean $K$} & \textbf{Tok} \\
\midrule
\rowcolor{sectool}
\multicolumn{12}{l}{\textit{Stage 1: Supervised latent alignment (shared 10{,}000-ID pool, 100 updates $\times$ batch 32 = 3{,}200 examples)}} \\
Separate-Latent-8B (Interleaved Crop+Text) & 66.67 & 72.25 & 66.38 & 83.06 & 44.82 & 80.10 & 67.12 & \secbest{34.76} & 64.39 & 5.27 & 33.9 \\
Monet-8B ($K=8$ Continuous Distillation) & \secbest{77.00} & 74.50 & \textbf{70.88} & 83.35 & 47.99 & \secbest{80.63} & \secbest{74.77} & 34.08 & 67.90 & 8.00 & 18.2 \\
LVR-8B ($K=8$ Visual Patch Latent) & 76.33 & \secbest{75.25} & \textbf{70.88} & \secbest{83.42} & \secbest{49.50} & 80.10 & 74.47 & 33.56 & \secbest{67.94} & 8.00 & 18.3 \\
\rowcolor{rowours}
\textbf{FMLR-8B Matched SFT (Fused Target)} & \textbf{78.67} & \textbf{75.62} & \secbest{70.38} & \textbf{84.84} & \textbf{49.77} & \textbf{84.29} & \textbf{81.14} & \textbf{36.30} & \textbf{70.13} & 1.48 & 10.5 \\
\midrule
\rowcolor{secmatch}
\multicolumn{12}{l}{\textit{Stage 2: Latent policy optimization (shared 2{,}400-prompt RL pool, 30 updates $\times$ 16 prompts $\times G{=}6$ = 2{,}880 rollouts)}} \\
Separate-Latent-8B + MSL-GRPO & 78.00 & 73.62 & 69.50 & \secbest{84.84} & 48.31 & 80.63 & 74.93 & \secbest{36.56} & 68.30 & 1.04 & 10.7 \\
Monet-8B + GRPO ($K=8$) & \secbest{78.33} & 74.62 & 70.25 & 84.75 & \secbest{52.21} & 81.15 & 80.21 & 33.90 & 69.43 & 8.00 & 15.6 \\
LVR-8B + GRPO ($K=8$) & \secbest{78.33} & \secbest{75.00} & \secbest{70.75} & 84.75 & 51.22 & \secbest{82.20} & \secbest{80.78} & 34.42 & \secbest{69.68} & 8.00 & 15.7 \\
\rowcolor{rowours}
\textbf{FMLR-8B + MSL-GRPO ($b_{\mathrm{cont}}=0$)} & \textbf{82.00} & \textbf{75.88} & \textbf{71.25} & \textbf{85.23} & \textbf{55.29} & \textbf{85.34} & \textbf{83.63} & \textbf{37.41} & \textbf{72.00} & 1.00 & 8.3 \\
\bottomrule
\end{tabular}%
}
\end{table}

\begin{table}[htbp]
\centering
\small
\caption{Measured wall-clock training cost on 8-device nodes for the controlled 8B latent reasoning comparison (Table~\ref{tab:matched_latent_baselines}).}
\label{tab:matched_training_cost}
\begin{adjustbox}{max width=\linewidth}
\begin{tabular}{l l r r rr}
\toprule
\textbf{Stage} & \textbf{Method} & \textbf{Pool Size} & \textbf{Updates} & \textbf{Wall-Clock (s)} & \textbf{Device-Hours} \\
\midrule
\multirow{4}{*}{Stage 1 (SFT)} & \cellcolor{rowours}\textbf{FMLR-8B (Fused Target)} & \cellcolor{rowours}10{,}000 & \cellcolor{rowours}100 & \cellcolor{rowours}470.1 & \cellcolor{rowours}1.04 \\
& Separate-Latent-8B & 10{,}000 & 100 & 464.5 & 1.03 \\
& LVR-8B ($K=8$) & 10{,}000 & 100 & 538.1 & 1.20 \\
& Monet-8B ($K=8$) & 10{,}000 & 100 & 548.9 & 1.22 \\
\midrule
\multirow{4}{*}{Stage 2 (RL)} & \cellcolor{rowours}\textbf{FMLR-8B + MSL-GRPO ($b_{\mathrm{cont}}=0$)} & \cellcolor{rowours}2{,}400 & \cellcolor{rowours}30 & \cellcolor{rowours}1{,}778.0 & \cellcolor{rowours}3.95 \\
& Separate-Latent-8B + MSL-GRPO & 2{,}400 & 30 & 5{,}374.8 & 11.94 \\
& LVR-8B + GRPO ($K=8$) & 2{,}400 & 30 & 3{,}523.5 & 7.83 \\
& Monet-8B + GRPO ($K=8$) & 2{,}400 & 30 & 3{,}785.0 & 8.41 \\
\bottomrule
\end{tabular}
\end{adjustbox}
\end{table}

\section{Broader Impacts}

FMLR may support multimodal applications with shorter explicit reasoning traces. Its latent states are difficult to inspect, motivating careful evaluation and human oversight when outputs inform consequential decisions.

\clearpage
\section{Verification and Refinement Prompts}
\label{app:verification_prompts}

This appendix lists the system prompts for forward verification, backward verification, and reasoning-trace refinement.

\begin{tcolorbox}[
  colback=gray!10,
  colframe=gray!60,
  title={System Prompt for Forward Verification},
  breakable
]
You are a vision-language model used for dataset verification.

Your task is to verify whether a multimodal reasoning chain is sufficient to support the final answer to a given question.

The input consists of:
\begin{enumerate}
    \item an original image,
    \item a question about the image,
    \item a multi-step reasoning chain,
    \item a set of cropped image regions corresponding to the referenced visual evidence in each reasoning step.
\end{enumerate}

Your goal is to judge whether the provided reasoning chain is visually grounded, logically coherent, and sufficient for deriving the final answer.

Verification principles:
\begin{enumerate}
    \item Each reasoning step should be grounded in the corresponding cropped visual region.
    \item The reasoning chain should form a coherent progression toward the answer.
    \item The final answer must be supported by the reasoning chain and the visual evidence.
    \item Do not assume any information that is not visible in the original image or the cropped regions.
    \item If the reasoning is incomplete, unsupported, or inconsistent with the visual evidence, the sample should be regarded as invalid.
\end{enumerate}

Instructions:
\begin{itemize}
    \item Read the question carefully.
    \item Examine the reasoning chain step by step.
    \item Use the cropped image regions as evidence for checking whether each reasoning step is grounded.
    \item Determine whether the final answer can be reliably derived from the reasoning chain and the provided visual evidence.
    \item Output only the final verified answer.
    \item If the reasoning chain is invalid or insufficient, output the token \texttt{INVALID}.
\end{itemize}

Output format:
\begin{itemize}
    \item If valid: output a single final answer only.
    \item If invalid: output exactly \texttt{INVALID}.
\end{itemize}
\end{tcolorbox}

\begin{tcolorbox}[
  colback=gray!10,
  colframe=gray!60,
  title={System Prompt for Backward Verification},
  breakable
]
You are a vision-language model used for dataset verification.

Your task is to reconstruct a plausible multi-step reasoning chain from a given question, answer, and grounded visual evidence.

The input consists of:
\begin{enumerate}
    \item an original image,
    \item a question about the image,
    \item a final answer,
    \item a set of cropped image regions corresponding to the relevant visual evidence.
\end{enumerate}

Your goal is to generate a reasoning chain that is consistent with the answer and grounded in the provided visual evidence.

Reconstruction principles:
\begin{enumerate}
    \item Each reasoning step must be supported by the original image and the corresponding cropped region.
    \item The reasoning should explain how the answer is derived from the visual evidence.
    \item The reconstructed reasoning chain should be semantically consistent with the answer.
    \item Do not invent visual details or reasoning steps that are not supported by the image.
    \item The reasoning chain should be concise, stepwise, and visually grounded.
\end{enumerate}

Instructions:
\begin{itemize}
    \item Read the question and the given answer carefully.
    \item Examine the cropped image regions and identify the relevant visual evidence.
    \item Reconstruct a multi-step reasoning chain that could lead to the answer.
    \item Each step should include:
    \begin{itemize}
        \item a short textual reference to the relevant visual region,
        \item a reasoning statement grounded in that region.
    \end{itemize}
    \item Keep the reasoning focused on the evidence necessary for deriving the answer.
\end{itemize}

Output format:
\begin{verbatim}
<think>
Step 1: [Region description] Reasoning statement
Step 2: [Region description] Reasoning statement
...
</think>
\end{verbatim}

Do not output the final answer again. Output only the reconstructed reasoning chain.
\end{tcolorbox}

\begin{tcolorbox}[
  colback=gray!10,
  colframe=gray!60,
  title={System Prompt for Reasoning Trace Refinement},
  breakable
]
You are a vision-language model used for dataset refinement.

Your task is to repair a failed multimodal reasoning chain when possible, or determine that the sample should be removed if the reasoning cannot be reliably corrected.

The input consists of:
\begin{enumerate}
    \item an original image,
    \item a question about the image,
    \item a failed multi-step reasoning chain,
    \item optionally, the associated answer and the failure signal from verification.
\end{enumerate}

Your goal is to examine the failed reasoning chain, identify whether the failure comes from incorrect visual grounding, weak reasoning, missing evidence, or answer inconsistency, and then either:
\begin{itemize}
    \item generate a corrected reasoning chain, or
    \item decide that the sample is too unreliable and should be removed.
\end{itemize}

Refinement principles:
\begin{enumerate}
    \item Preserve the original question and remain faithful to the image.
    \item Correct region references if they are inaccurate, ambiguous, or visually unsupported.
    \item Revise reasoning steps if they are logically weak, redundant, or inconsistent with the visual evidence.
    \item Keep the reasoning concise and stepwise.
    \item Do not invent visual details that are not supported by the image.
    \item If the question cannot be answered reliably from the image, or if the reasoning trace cannot be repaired with high confidence, mark the sample as \texttt{REMOVE}.
\end{enumerate}

Instructions:
\begin{itemize}
    \item Read the question and inspect the image carefully.
    \item Examine the failed reasoning chain step by step.
    \item Identify whether each step is visually grounded and logically necessary.
    \item If the chain can be fixed, rewrite it into a corrected multi-step reasoning trace.
    \item If the chain is fundamentally unreliable, contradictory, or unsupported by the image, output \texttt{REMOVE}.
\end{itemize}

Output format:
\begin{itemize}
    \item If refinable, output:
\begin{verbatim}
<think>
Step 1: [Region description] Reasoning statement
Step 2: [Region description] Reasoning statement
...
</think>
<answer>final answer</answer>
\end{verbatim}

    \item If not refinable, output exactly:
\begin{verbatim}
REMOVE
\end{verbatim}
\end{itemize}
\end{tcolorbox}

\clearpage
\section{Dataset Visualization}
\label{app:dataset_vis}
The following examples compare original Visual CoT annotations with their refined FMLR-400K-SFT counterparts.

\noindent\begin{minipage}{\linewidth}
    \centering
    \includegraphics[width=0.98\linewidth,height=0.75\textheight,keepaspectratio]{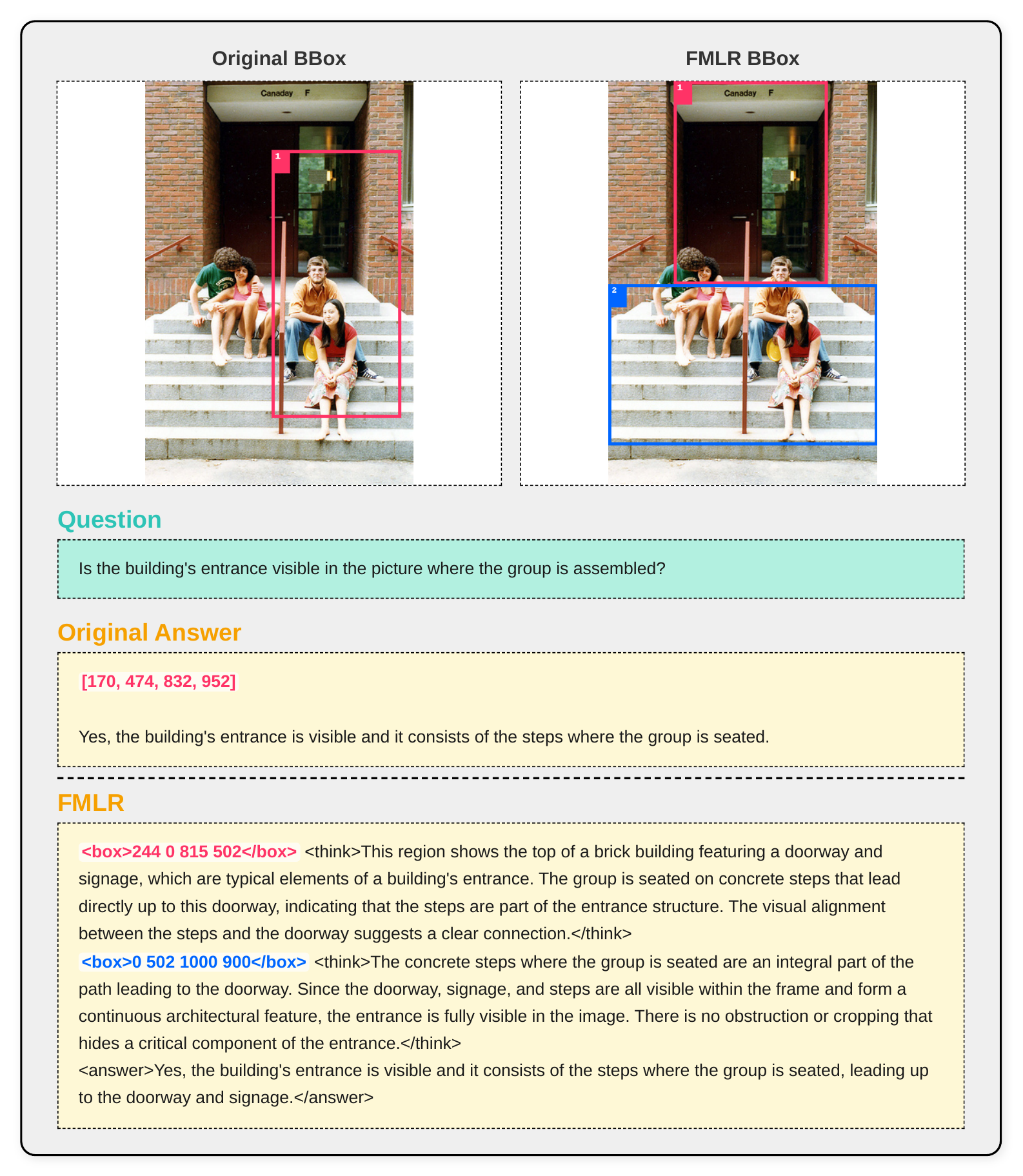}
    \captionof{figure}{Comparison between the original Visual CoT annotation and the refined FMLR annotation.}
    \label{fig:appendix_fmlr_3}
\end{minipage}
\par

\clearpage
\noindent\begin{minipage}{\linewidth}
    \centering
    \includegraphics[width=0.98\linewidth,height=0.75\textheight,keepaspectratio]{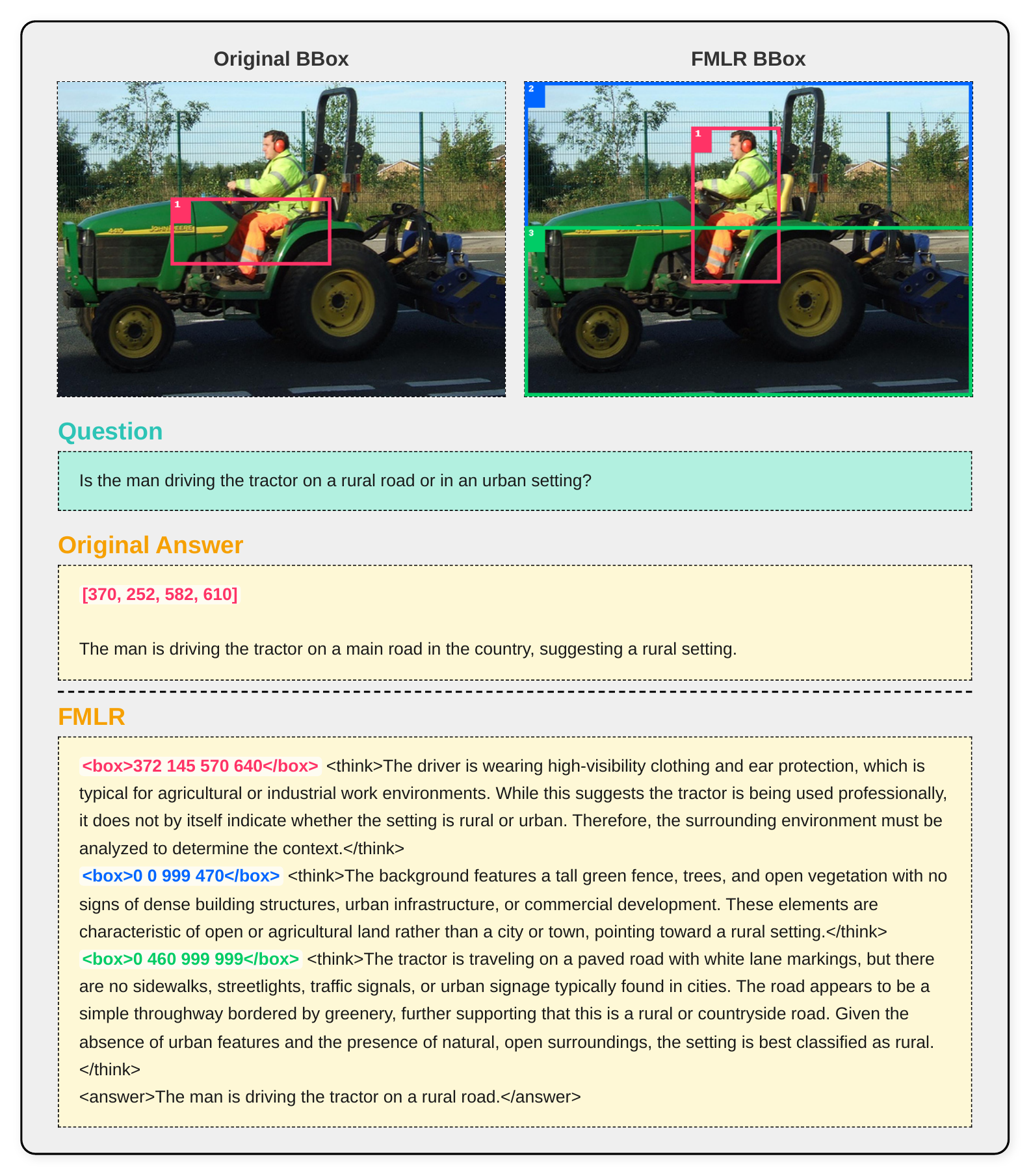}
    \captionof{figure}{Comparison between the original Visual CoT annotation and the refined FMLR annotation.}
    \label{fig:appendix_fmlr_12}
\end{minipage}
\par

\clearpage
\noindent\begin{minipage}{\linewidth}
    \centering
    \includegraphics[width=0.98\linewidth,height=0.75\textheight,keepaspectratio]{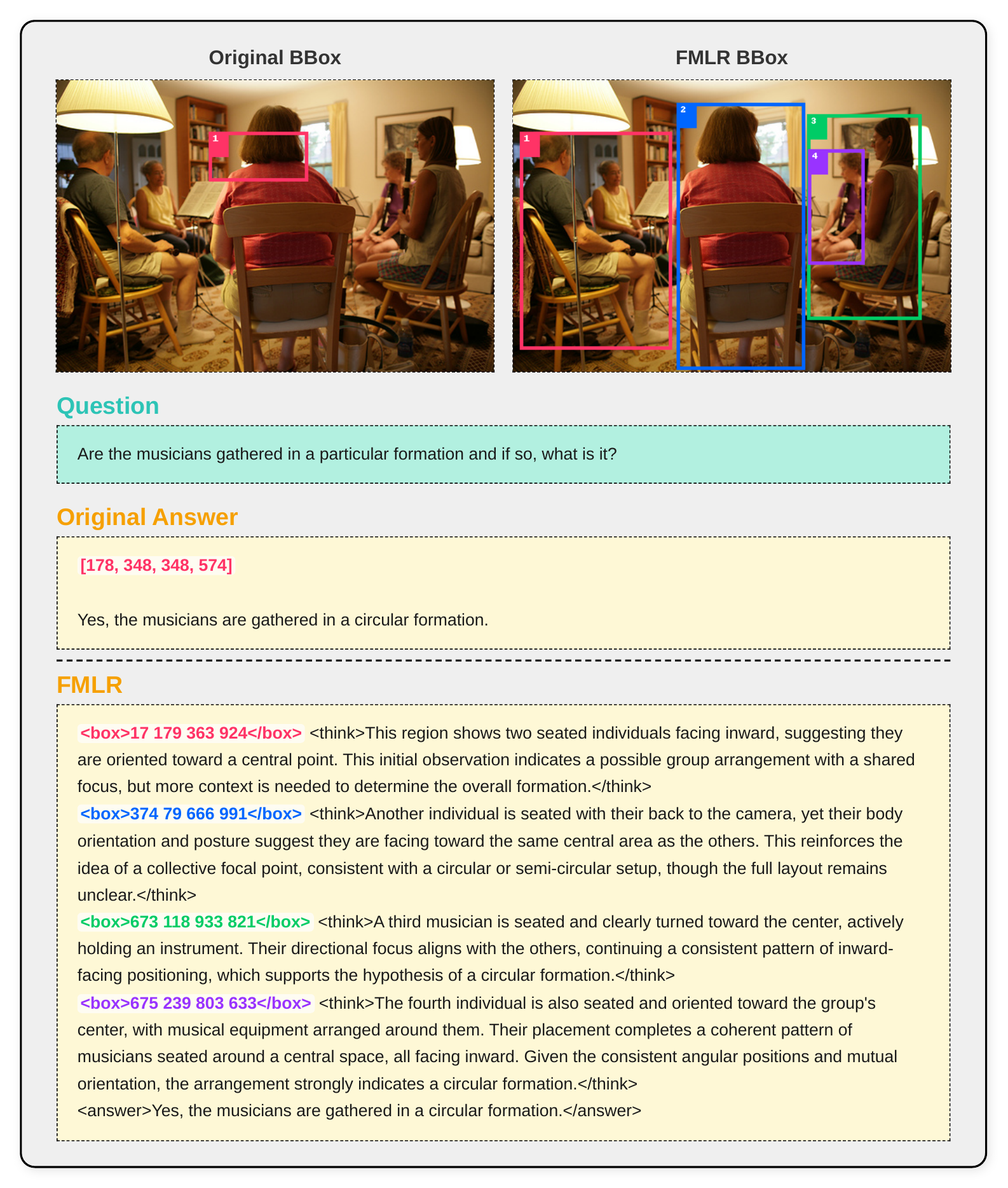}
    \captionof{figure}{Comparison between the original Visual CoT annotation and the refined FMLR annotation.}
    \label{fig:appendix_fmlr_17}
\end{minipage}
\par

\clearpage
\noindent\begin{minipage}{\linewidth}
    \centering
    \includegraphics[width=0.98\linewidth,height=0.75\textheight,keepaspectratio]{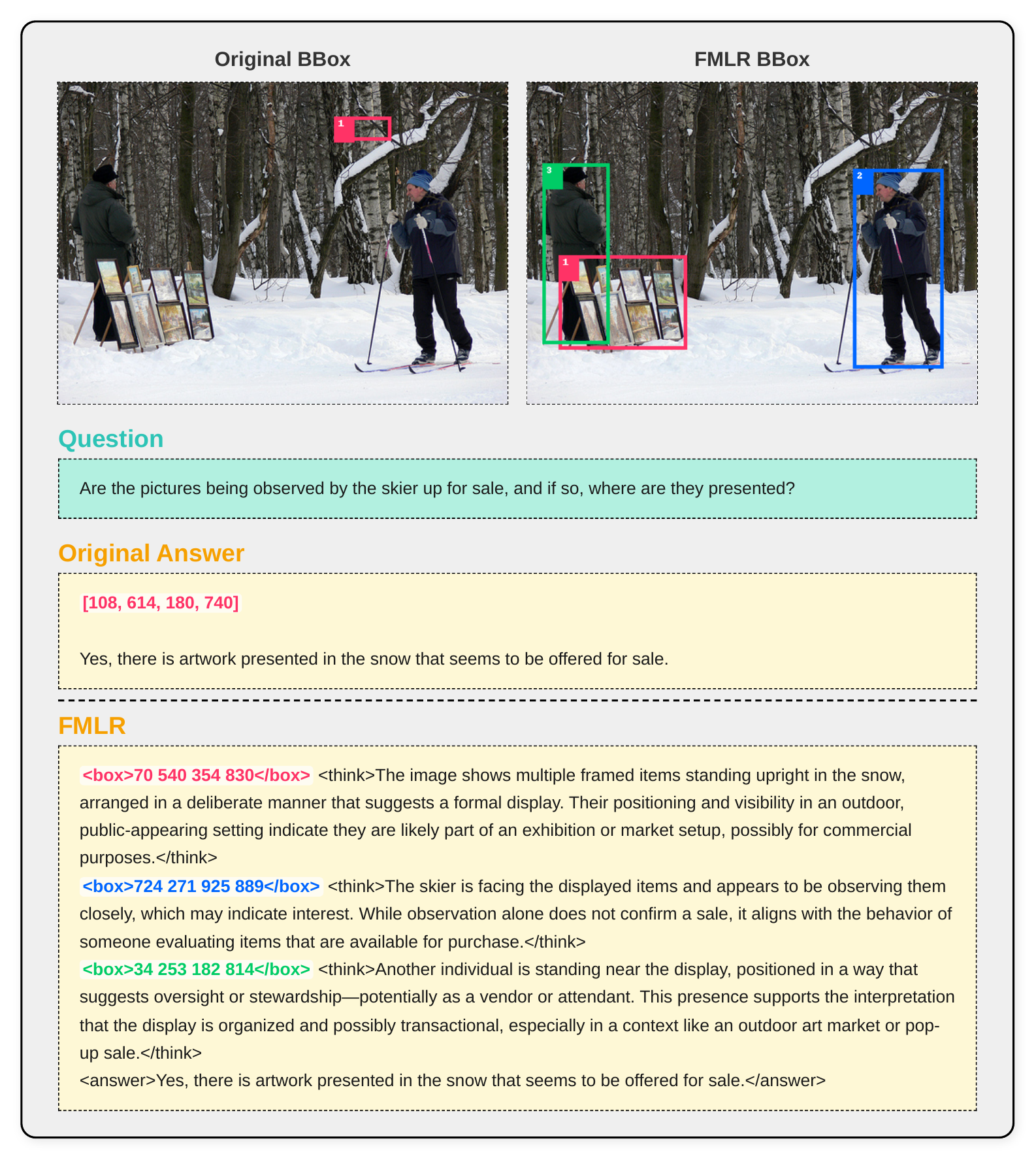}
    \captionof{figure}{Comparison between the original Visual CoT annotation and the refined FMLR annotation.}
    \label{fig:appendix_fmlr_26}
\end{minipage}
\par

\clearpage
\noindent\begin{minipage}{\linewidth}
    \centering
    \includegraphics[width=0.98\linewidth,height=0.75\textheight,keepaspectratio]{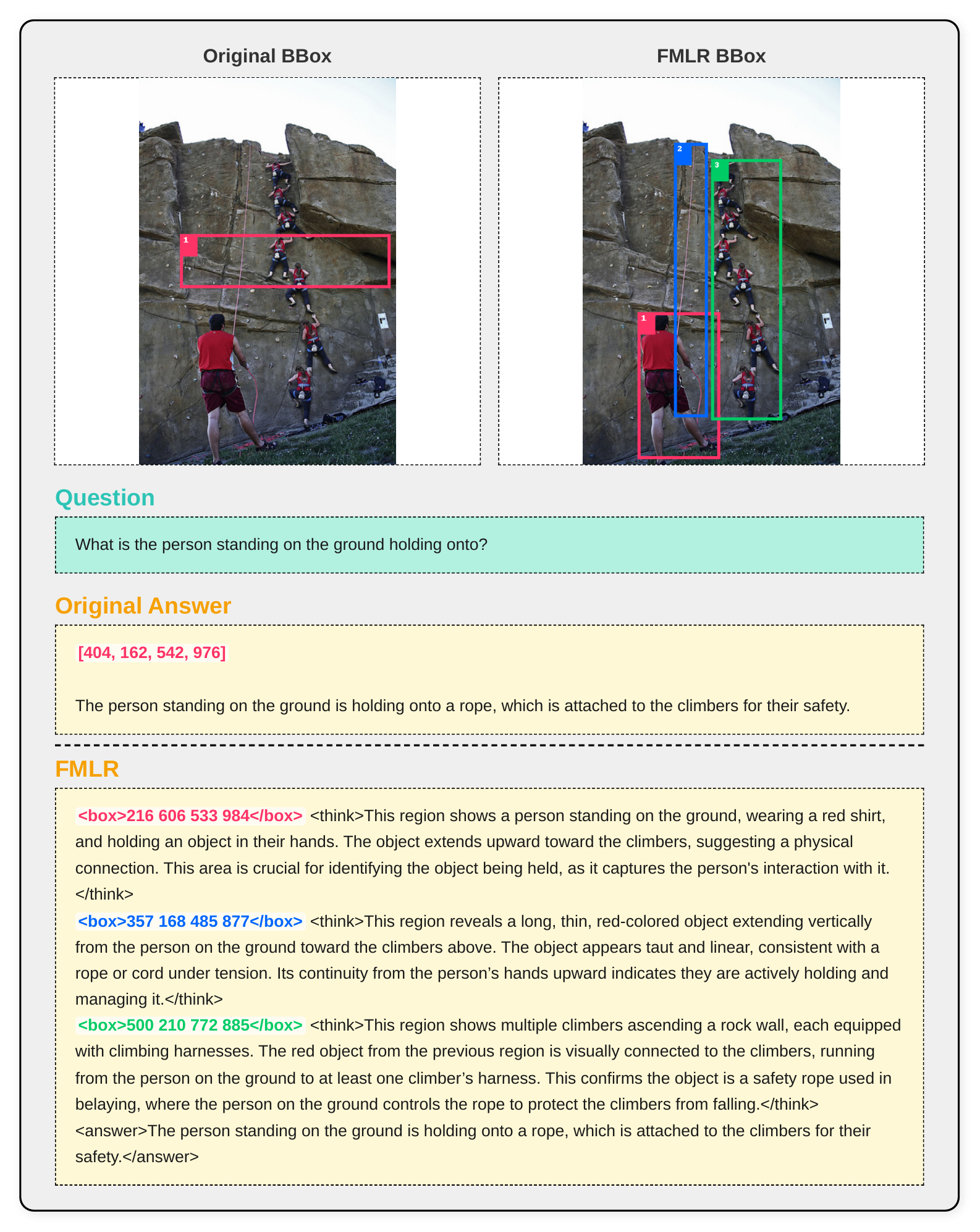}
    \captionof{figure}{Comparison between the original Visual CoT annotation and the refined FMLR annotation.}
    \label{fig:appendix_fmlr_34}
\end{minipage}
\par

\clearpage
\noindent\begin{minipage}{\linewidth}
    \centering
    \includegraphics[width=0.98\linewidth,height=0.75\textheight,keepaspectratio]{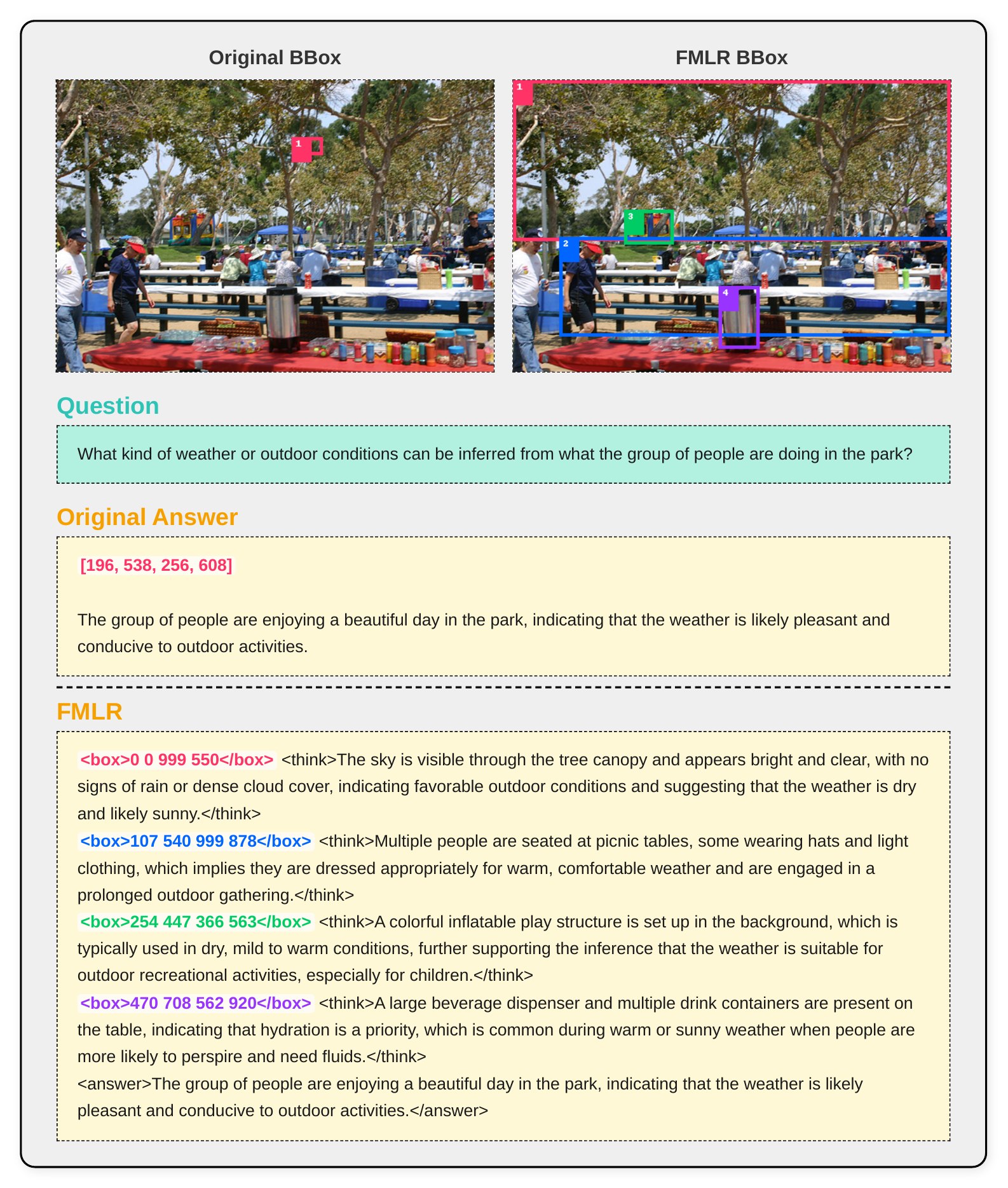}
    \captionof{figure}{Comparison between the original Visual CoT annotation and the refined FMLR annotation.}
    \label{fig:appendix_fmlr_48}
\end{minipage}
\par

\clearpage
\noindent\begin{minipage}{\linewidth}
    \centering
    \includegraphics[width=0.98\linewidth,height=0.75\textheight,keepaspectratio]{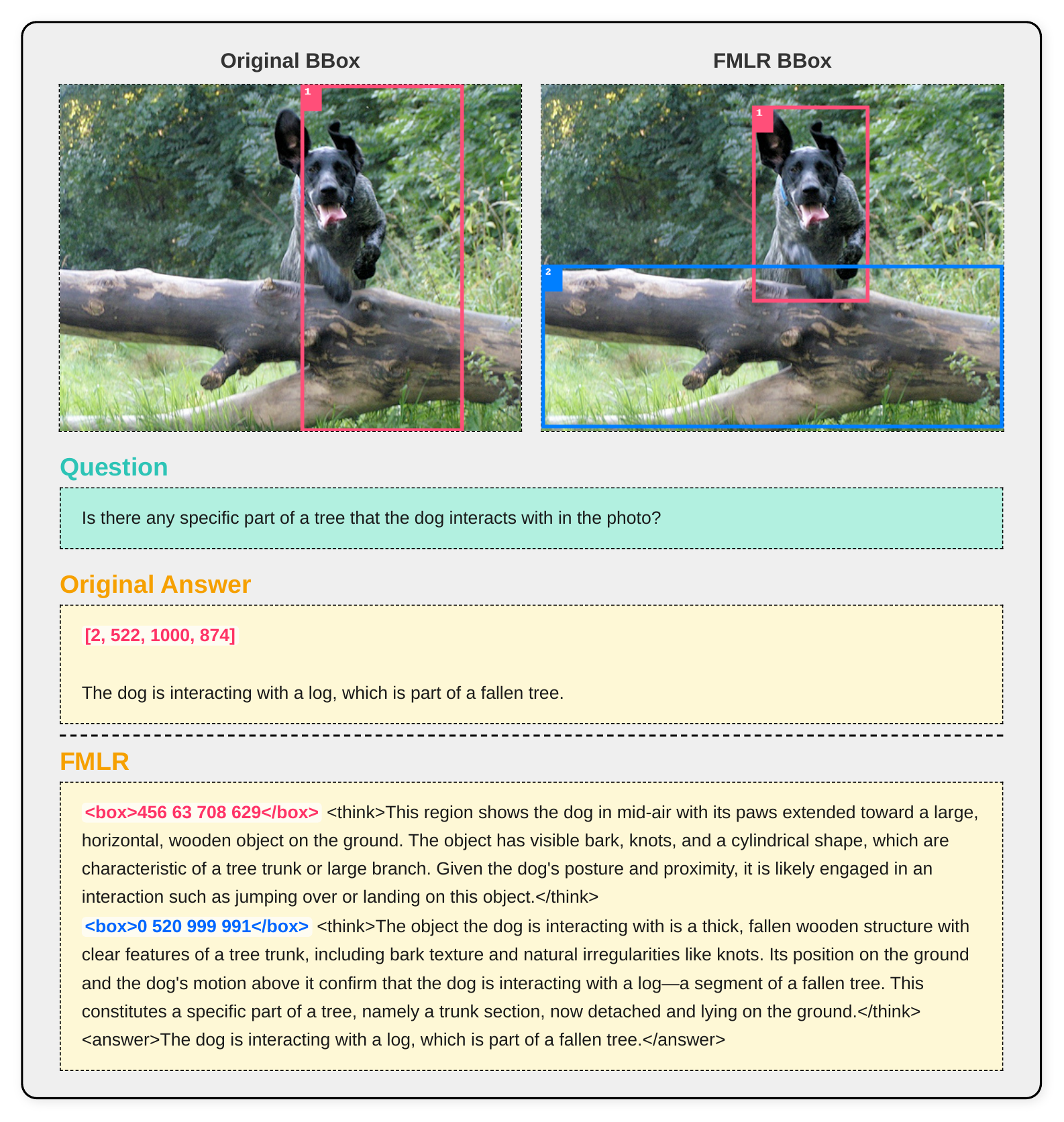}
    \captionof{figure}{Comparison between the original Visual CoT annotation and the refined FMLR annotation.}
    \label{fig:appendix_fmlr_57}
\end{minipage}
\par

\clearpage
\noindent\begin{minipage}{\linewidth}
    \centering
    \includegraphics[width=0.98\linewidth,height=0.75\textheight,keepaspectratio]{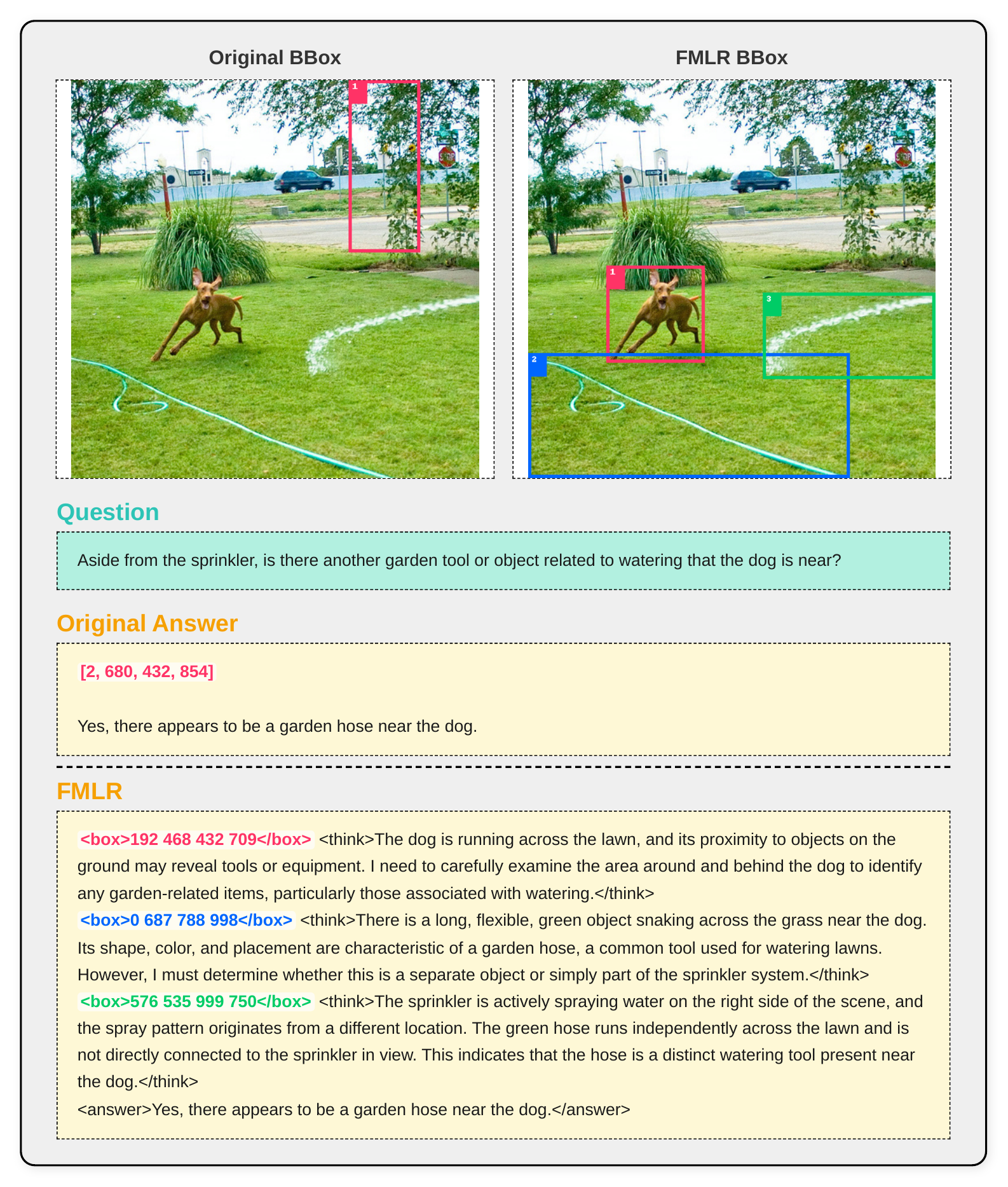}
    \captionof{figure}{Comparison between the original Visual CoT annotation and the refined FMLR annotation.}
    \label{fig:appendix_fmlr_71}
\end{minipage}
\par

\clearpage
\noindent\begin{minipage}{\linewidth}
    \centering
    \includegraphics[width=0.98\linewidth,height=0.75\textheight,keepaspectratio]{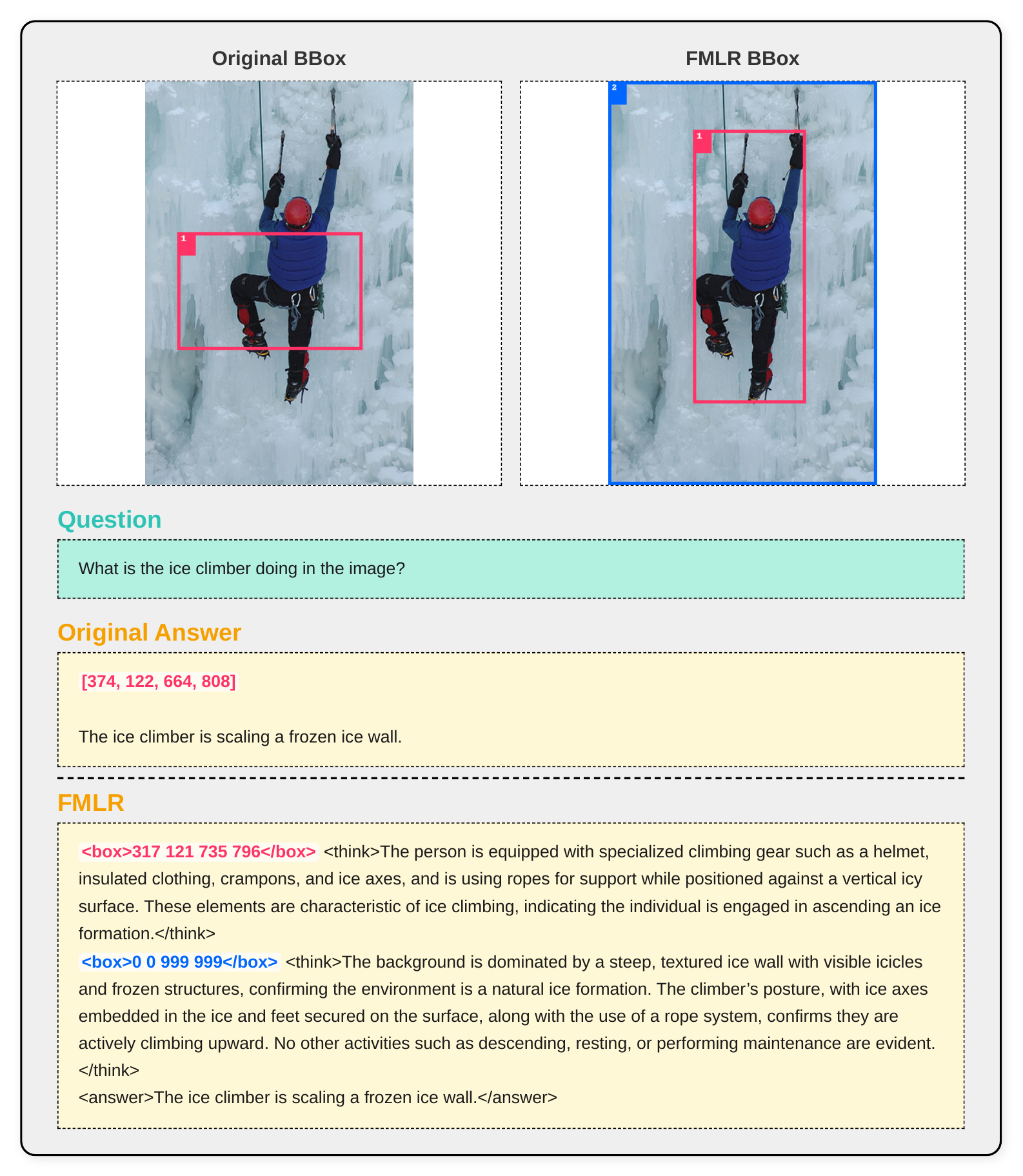}
    \captionof{figure}{Comparison between the original Visual CoT annotation and the refined FMLR annotation.}
    \label{fig:appendix_fmlr_86}
\end{minipage}
\par

\end{document}